%% file: iclr2027_conference.tex
\documentclass{article} 
\usepackage{iclr2027_conference,times}

\input{math_commands.tex}

\usepackage{amsmath,amssymb}
\usepackage{graphicx}
\usepackage{capt-of}
\usepackage{wrapfig}
\usepackage{booktabs}
\usepackage{array}
\usepackage{multirow}
\usepackage{algorithm}
\usepackage{algpseudocode}
\usepackage{xcolor}
\usepackage{colortbl}
\definecolor{bestcell}{RGB}{248, 226, 188}   
\definecolor{secondcell}{RGB}{210, 228, 245} 
\newcommand{\bestnum}[1]{{\setlength{\fboxsep}{1.2pt}\colorbox{bestcell}{\textbf{#1}}}}
\newcommand{\secondnum}[1]{{\setlength{\fboxsep}{1.2pt}\colorbox{secondcell}{\textbf{#1}}}}
\newcommand{\bestpart}{\bestnum}
\newcommand{\secondpart}{\secondnum}
\newcommand{\alf}[2]{#1\,/\,#2}
\usepackage{tikz}
\usepackage{hyperref} 
\usepackage{url}
\usepackage{enumitem}
\usepackage[most]{tcolorbox}
\usetikzlibrary{arrows.meta,positioning}

\newcommand{\rev}[1]{#1}                       
\newcommand{\sd}[1]{\textsubscript{\,#1}}      

\tcbset{
    promptstyle/.style={
        enhanced jigsaw,
        breakable,
        colback=gray!8,
        colframe=black!55,
        boxrule=0.8pt,
        arc=3pt,
        left=8pt, right=8pt, top=6pt, bottom=6pt,
        before skip=10pt, after skip=10pt,
        attach boxed title to top left={yshift=-2.5mm, xshift=3mm},
        fonttitle=\bfseries\small,
        colbacktitle=black!65,
        coltitle=white,
        boxed title style={arc=2pt, boxrule=0pt},
        before upper={\setlength{\parindent}{0pt}\setlength{\parskip}{0.6\baselineskip}},
    }
}

\title{DuetHarness: Bidirectional Policy–Harness Co-Optimization for LLM Agents}

\author{Wenxin Xu\textsuperscript{1}, Chen Jason Zhang\textsuperscript{1},
Xiao-Yong Wei\textsuperscript{1}, Yuanfeng SONG\\
\textsuperscript{1}\ Hong Kong Polytechnic University
}

\iclrfinalcopy
\begin{document}

\maketitle
\lhead{Preprint}

\begin{abstract}
The capability of a large language model (LLM) agent depends jointly on its \emph{policy} and its \emph{harness}, the executable runtime that mediates interaction with the environment. Existing work either optimizes one side or updates both, but learning still remains essentially one-sided. Co-optimization is difficult because the policy and harness control separate strategies, yet each update changes the problem faced by the other. In this paper, we cast their interaction as a common-payoff game in which each side is improved against the other's current configuration. The idealized fixed point of this coupling is a mutual best response, a Nash equilibrium of this game. We therefore introduce \textbf{DuetHarness}, which implements this coupling by alternating learned updates analogous to approximate best-response steps. With the policy frozen, the editor learns to revise the harness from rollout feedback; with the harness fixed, the policy adapts to it by training against both the current and historical harnesses. Across three agent benchmarks with Qwen3.5-9B, DuetHarness consistently outperforms the corresponding vanilla agent and strong baselines. Ablations show that these gains rely on the alternating co-optimization rather than simply optimizing both sides. Our code is available at \url{https://github.com/wxxv/DuetHarness}.
\end{abstract}

\section{Introduction}
\label{sec:intro}

A large language model (LLM) agent solves tasks through multi-turn interaction with environments \citep{yao2023react,liu2024agentbench}, mediated by an executable layer around the model commonly referred to as the \emph{harness} \citep{meng2026harnesssurvey,zhou2026externalization}. The model, or \emph{policy}, determines how to act, while the harness governs what the policy observes, which actions it can take, how those actions are executed, and how interaction unfolds over time \citep{yang2024sweagent}. The harness is therefore far from an implementation detail, that across eight model backends, the best and worst of six harnesses differ by as much as 23.8 points \citep{yao2026harnessbench}. Agent capability is thus better viewed as a property of the joint model--harness configuration than of model weights alone.

\begin{figure}[t]
\centering
\includegraphics[width=\linewidth]{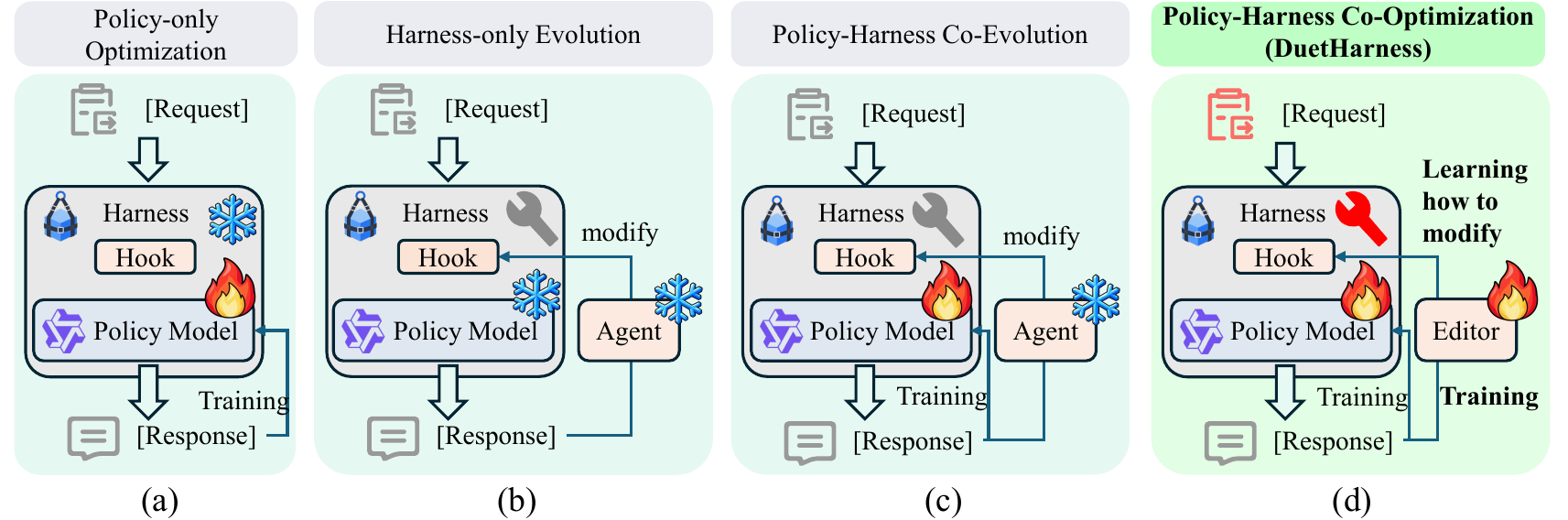}
\vspace{-20pt}
\caption{Comparison of policy--harness training paradigms.
(a)~Policy-only optimization trains the policy under a frozen harness.
(b)~Harness-only evolution freezes the policy and lets a non-learning agent modify the harness.
(c)~Policy--harness co-evolution updates both objects, but harness edits still come from a frozen proposer.
(d)~DuetHarness trains both the policy and a harness editor, so each side learns how to respond to the other.}
\label{fig:paradigms}
\vspace{-10pt}
\end{figure}

Existing approaches to agent training fall into three broad paradigms, as shown in Figure~\ref{fig:paradigms}. Conventional methods (a) fix the harness and train the policy under a predefined interaction interface \citep{song2024eto,zhou2024archer,qi2025webrl,jin2025searchr1,wang2025ragen,jiang2026harness1}. A second line of work (b) instead freezes the policy and modifies the harness through evolution or fine-tuning \citep{lee2026metaharness,lou2026autoharness,lin2026ahe,zhang2026aevo,shao2026harnessr1}. More recent methods (c) modify the policy and harness jointly \citep{chen2026coharness,chen2026harnessforge,darwin2026harnessx,luo2026hase}. Yet even in these methods, learning typically remains one-sided: the policy learns from experience, whereas harness updates are produced by a fixed proposer that does not itself learn from the outcomes of its edits. This asymmetry raises a natural question: \emph{when the policy and harness shape each other's learning process, can agents benefit from allowing both sides to learn?}

Policy--harness co-optimization poses a two-sided coordination challenge, that each side controls a separate strategy, yet changing either changes the problem faced by the other. Both sides are scored by the same task reward, but model weights and executable programs cannot be optimized jointly. An update that helps one side against a frozen counterpart can also stop working after the other side adapts. We therefore model them as players in a common-payoff game. Each side is improved against the counterpart's current configuration (\S\ref{sec:formulation}). This mutual-response coupling, whose idealized fixed point is a \emph{mutual best response}, that is a Nash equilibrium of this game, naturally motivates alternating learned responses.

Accordingly, we propose \textbf{DuetHarness}, which places the policy and harness editor in an alternating reinforcement-learning loop (Figure~\ref{fig:paradigms} (d)).
In \emph{Phase-E}, the policy is frozen while the editor learns to improve the current harness from rollout-derived evidence. Candidate patches are evaluated both on the failures that motivated them and on a task-disjoint transfer batch hidden from the editor, encouraging edits that repair observed failures without overfitting to them. The learned editor then produces a persistent patch that is incorporated into the harness. In \emph{Phase-P}, the editor is frozen while the policy is trained with agentic GRPO under the updated harness and a pool of historical harnesses, reducing over-specialization to the latest runtime. Both sides inherit the result of each round, so the editor continually responds to policy drift while the policy adapts to harness drift. Each side is thus updated against the other's current configuration, a mutual-best-response coupling analogous to approximate best response.

We evaluate DuetHarness on three agent benchmarks, WebShop \citep{yao2022webshop}, ALFWorld \citep{shridhar2021alfworld}, and DBBench \citep{liu2024agentbench}, with both the policy and harness editor initialized from the same Qwen3.5-9B base model \citep{qwen2026qwen35}. On all benchmarks, DuetHarness substantially improves over the corresponding vanilla agent and consistently outperforms strong baselines. On WebShop \citep{yao2022webshop}, for example, starting from the raw base policy and a deliberately minimal harness, ten rounds of alternation raise held-out test success rate from 22.2\% to 45.8\% (+23.6\%; shaped score 0.478 to 0.740), while reducing environment steps per episode from 7.8 to 4.4. Ablation studies further isolate the contribution of DuetHarness's key design choices, that policy-only training (38.6\%) and editor-only training (27.4\%) both fall short of the full 45.8\%, while sequentially training the editor before policy reaches only 40.0\%. Additional analysis further demonstrates how the two sides respond to each other over rounds.
Our contributions are as follows.
\begin{itemize}
\item We formulate policy--harness co-adaptation as a common-payoff game and use mutual best response as a stable target for the two independently controlled components.

\item We propose \textbf{DuetHarness}, an alternating reinforcement learning framework for policy--harness co-optimization. A learnable harness editor adapts the runtime to the evolving policy, while the policy is trained against both the updated harness and historical harnesses, enabling the two sides to continually adapt to each other.

\item Experimental results on three agent benchmarks indicate DuetHarness consistently improves over vanilla agents and strong baselines. Ablations further show that the gains depend on the alternating policy--harness co-optimization.
\end{itemize}

\section{Related Work}
\label{sec:related}

\paragraph{Harness Evolution.}
Recent work treats the agent harness as an optimization target rather than fixed infrastructure.
Meta-Harness searches over executable harness code using prior implementations, execution traces, and evaluation scores \citep{lee2026metaharness}, while AutoHarness synthesizes code-based harnesses through iterative environment feedback \citep{lou2026autoharness}.
Agentic Harness Engineering (AHE) further expands the editable space to prompts, tools, middleware, skills, and memory \citep{lin2026ahe}, and AEVO allows a meta-agent to modify the mechanism that drives future evolution \citep{zhang2026aevo}.
RSIV-Harness revises the harness using failure traces and screens the revisions with anchor and memory checks while keeping the policy fixed \citep{lu2026rsiv}.
These methods demonstrate the effectiveness of automatically improving model-external runtime structures, but their harness proposers are generally fixed.
Harness-R1 goes further by training a dedicated harness engineer with outcome-grounded reinforcement learning, yet keeps the target agent frozen \citep{shao2026harnessr1}.
Unlike these methods, DuetHarness continually trains the policy in the alternating loop to adapt to the continually updating harness.

\paragraph{Policy Optimization for LLM Agents.}
A complementary line of work improves the model-side policy through supervised or reinforcement learning from interactive trajectories \citep{song2024eto,zhou2024archer,qi2025webrl,jin2025searchr1,wang2025ragen}.
Such methods enhance planning, tool use, search \citep{wei2013coaching,wei2012mining}, and long-horizon decision making, while typically assuming a fixed runtime interface.
Harness-1, for example, shows that carefully designed state-externalizing harnesses can substantially improve policy learning by moving routine bookkeeping from the model into the environment \citep{jiang2026harness1}.
However, once policy optimization changes the agent's behavior, a fixed harness cannot adapt to the new failure modes that emerge.
DuetHarness therefore treats policy learning and harness adaptation as coupled processes rather than optimizing the policy under a stationary scaffold.

\paragraph{Policy--Harness Co-Evolution.}
Recent systems have begun to jointly adapt both sides.
Co-Harness alternates harness repair with model fine-tuning \citep{chen2026coharness}, HarnessForge combines fault-guided harness tailoring with harness-conditioned policy alignment \citep{chen2026harnessforge}, and HarnessX couples symbolic harness adaptation with model reinforcement learning \citep{darwin2026harnessx}.
These methods establish the value of co-adapting runtime structure and model behavior.
However, the two sides remain asymmetric, where policy parameters are learned from interaction outcomes, whereas harness updates are still generated by a fixed critic, meta-agent, or symbolic optimizer.
DuetHarness instead makes both sides learned responders, alternating learning of the harness editor and the policy.
Thus, our focus is not only on jointly changing the policy and harness, but on jointly learning how each should improve in response to the other.

\section{Problem Formulation}
\label{sec:formulation}

We consider an LLM agent as a coupled system consisting of a model-side \emph{policy} and a model-external \emph{harness}. Let $x\sim\mathcal{D}$ denote a task, $\pi_\phi$ a policy parameterized by $\phi$, and $h\in\mathcal{H}$ an executable harness that controls context construction, tool interaction, state management, feedback, recovery, and termination. Running $\pi_\phi$ inside $h$ produces a trajectory $\tau(\pi_\phi,h,x)$, which receives task reward
\[
R(\tau(\pi_\phi,h,x),x)\in[0,1].
\]
Their common payoff is 
\begin{equation}
J(\pi_\phi,h)=\mathbb{E}_{x\sim\mathcal{D}}\left[R(\tau(\pi_\phi,h,x),x)\right].
\label{eq:objective}
\end{equation}
This payoff evaluates a policy--harness pair $(\pi_\phi,h)$.

\paragraph{Mutual best response.}
Maximizing $J$ jointly over $\pi_\phi$ and $h$ is intractable, since one side is a differentiable parameter vector and the other an executable program.
Rather than pursue the global joint optimum, we therefore settle for a weaker but attainable target, a \emph{mutual best response} pair which neither side can improve $J$ on its own.
For a fixed harness, define the ideal policy response as
\[
\mathfrak{B}_{\pi}(h)=\arg\max_{\pi_\phi}J(\pi_\phi,h),
\]
while for a fixed policy, define the ideal harness response as
\[
\mathfrak{B}_{h}(\pi_\phi)=\arg\max_{h\in\mathcal{H}}J(\pi_\phi,h).
\]
A pair $(\pi_{\phi^*},h^*)$ satisfies mutual best response if
\begin{equation}
\pi_{\phi^*}\in\mathfrak{B}_{\pi}(h^*),\qquad h^*\in\mathfrak{B}_{h}(\pi_{\phi^*}).
\label{eq:mutual_br}
\end{equation}
This pair is a pure-strategy Nash equilibrium of a common-payoff game, neither side can improve $J$ unilaterally. It is the idealized fixed point of the coupling, but not necessarily a global joint optimum.

\paragraph{Why two-sided co-optimization?}
Single-sided optimization satisfies only one response condition and may leave residual improvement on the frozen side. Starting from $(\pi_{\phi_t},h_t)$, suppose the harness takes an exact best response $h_{t+1}\in\mathfrak{B}_{h}(\pi_{\phi_t})$, followed by a policy best response $\pi_{\phi_{t+1}}\in\mathfrak{B}_{\pi}(h_{t+1})$. Then, by definition,
\begin{equation}
J(\pi_{\phi_{t+1}},h_{t+1})
\geq
J(\pi_{\phi_t},h_{t+1})
\geq
J(\pi_{\phi_t},h_t).
\label{eq:response_improvement}
\end{equation}
Thus, after a harness update, adapting the policy can only preserve or improve $J$ in the idealized setting, with a strict gain unless the policy is already a best response. The argument is symmetric, that one-sided optimization can leave improvement on the frozen side, motivating alternating updates without implying global optimality.

\paragraph{Learning the harness response.}
Unlike the policy, the harness is an executable program rather than a differentiable parameter vector. We therefore introduce a parameterized harness editor $H_\theta$ as a learned approximate solver for $\mathfrak{B}_{h}$. Given rollout-derived evidence $s(\pi_\phi,h)$ and the current harness $h$, the editor generates a patch
\[
p\sim H_\theta(\cdot\mid s(\pi_\phi,h),h),\qquad h'=\mathrm{Apply}(h,p).
\]
The editor itself is not a third participant in Eq.~\ref{eq:mutual_br}; it parameterizes how a harness response is generated, while the deployed object remains $h$.

In practice, both responses are approximate due to finite rollouts, restricted patch spaces, and finite optimization budgets. DuetHarness therefore alternates learned updates of the form
\[
h_{t+1}\approx\mathfrak{B}_{h}(\pi_{\phi_t}),\qquad
\pi_{\phi_{t+1}}\approx\mathfrak{B}_{\pi}(h_{t+1}),
\]
so that the harness continually responds to policy changes, while the policy in turn adapts to the evolving runtime.

\section{DuetHarness}
\label{sec:method}

\begin{figure}[t]
  \centering
  \includegraphics[width=\linewidth]{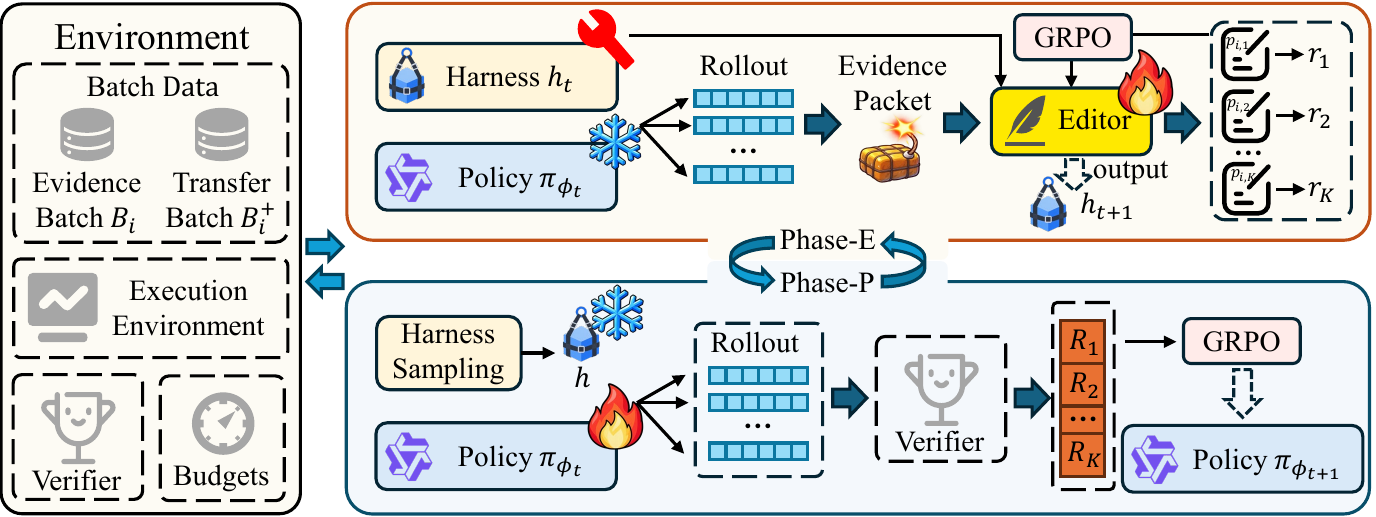}
  \caption{Overview of DuetHarness.
  Each round alternates two reinforcement-learning phases so that each side learns to respond to the other.
  Phase-E freezes $(\pi_{\phi_t},h_t)$, compresses rollouts into an evidence packet, and trains the editor with GRPO on $K$ candidate patches scored by paired reward on an evidence batch $B_i$ and a task-disjoint transfer batch $B_i^+$ hidden from the editor; the updated editor then writes a persistent patch $h_{t+1}$.
  Phase-P freezes the editor and trains the policy with GRPO under a harness sampled from $h_{t+1}$ and the historical pool, producing $\pi_{\phi_{t+1}}$.}
  \label{fig:duetharness}
\end{figure}

DuetHarness instantiates the mutual-response coupling in \S\ref{sec:formulation} with a learned harness editor $H_\theta$ and an agent policy $\pi_\phi$. Training consists of an editor initialization stage followed by $T$ alternating rounds. Round $t$ begins from $(\phi_t,\theta_t,h_t)$. Phase-E holds the policy and harness fixed, optimizes the editor from rollout evidence, and uses the updated editor to produce $h_{t+1}$. Phase-P then holds the editor and $h_{t+1}$ fixed while optimizing the policy to $\pi_{\phi_{t+1}}$. The resulting policy, editor, and harness initialize the next round. Figure~\ref{fig:duetharness} and Algorithm~\ref{alg:duetharness} summarize the procedure.

\subsection{An Editable Agent Harness}
\label{sec:editable_harness}

We represent a harness $h$ as an ordered collection of executable hooks together with bounded runtime parameters. The runtime exposes editable hook locations before the first decision (\texttt{on\_episode\_start}), before each model call (\texttt{on\_before\_decision}), before an action reaches the environment (\texttt{on\_before\_action}), after environment feedback (\texttt{on\_after\_feedback}), and, on benchmarks whose episodes end with an irreversible submission, before it (\texttt{on\_before\_commit}). A hook reads policy-visible state (the current observation, the pending action, a compact interaction history, and the remaining budget) together with a scratch space shared across hooks that serves as harness memory. Depending on its location it may inject guidance, rewrite the context the policy is about to read, normalize the pending action, or refuse it and re-ask. Appendix~\ref{app:harness} gives the full interface, the effects permitted at each location, the parameter ranges, and the initial harness $h_0$.

The editor changes $h$ by generating a structured patch $p$ built from four operations: \texttt{add\_hook}, \texttt{replace\_hook}, \texttt{delete\_hook}, and \texttt{set\_param}. We write $\mathcal{V}:P\to\{0,1\}$ for the predicate that a patch conforms to the schema and passes the checks required before evaluation: static validation, sandboxed compilation of every hook body, parameter-range checks, and a test that the patch changes the harness. A patch with $\mathcal{V}(p)=0$ is never installed and never run. Appendix~\ref{app:patch} specifies the schema and each check.

\subsection{Editor Cold Start via Supervised Fine-Tuning}
\label{sec:editor_cold_start}

Before the first alternating round, we initialize the editor using patch demonstrations. We roll out the base policy $\pi_{\phi_0}$ under a harness $h$ and compress each batch of episodes into an evidence packet $s_i$, that is a policy-visible summary of how the episodes ended, aggregate trajectory statistics such as invalid actions, repetition, and stagnation, which installed hooks fired, and a few representative action--observation excerpts. Appendix~\ref{app:packet} gives the exact fields, the excerpt selection rule, and the compression budget. Here $h$ is the harness that produced the rollouts, mostly the default runtime $h_0$, together with a few deliberately degraded variants, since a teacher shown $h_0$ alone has nothing worth deleting or retuning and only ever writes new hooks. Conditioned on $(s_i,h)$, a teacher editor samples candidate patches, each scored by the same validator and paired evaluation used in Phase-E. Appendix~\ref{app:prompt} gives the prompt and response protocol, and Appendix~\ref{app:coldstart} the degraded variants and the filtering procedure. Let $\mathcal{C}_i:P\to\{0,1\}$ indicate that the evaluations on both paired batches finish. We retain candidates with non-negative paired reward and form the SFT dataset
\begin{equation}
\mathcal D_{\mathrm{SFT}}
=\big\{(s_i,h,p):p\sim H_{\mathrm{teach}}(\cdot\mid s_i,h),\;
\mathcal{V}(p)=\mathcal{C}_i(p)=1,~ r_i(p)\geq0\big\}.
\label{eq:coldstart_dataset}
\end{equation}
Here $r_i$ is the paired reward of Eq.~\ref{eq:paired_reward}. The non-negative threshold keeps patches that improve the paired reward or leave it unchanged, discarding only harmful ones. We train the editor with the supervised objective
\begin{equation}
\mathcal L_{\mathrm{SFT}}(\theta)=-\mathbb E_{(s_i,h,p)\sim\mathcal D_{\mathrm{SFT}}}\log H_\theta(p\mid s_i,h).
\label{eq:editor_sft}
\end{equation}
The resulting parameters define $\theta_0$. The policy is not cold-started that $\phi_0$ is the unmodified base-model weights, and its first update occurs in Phase-P.

\subsection{Alternating Policy--Harness Reinforcement Learning}
\label{sec:alternating_learning}

Starting from the policy, editor, and harness $(\pi_{\phi_0},\theta_0,h_0)$, training proceeds in $T$ alternating rounds. At round $t$, we draw a task block $\mathcal B_t\subset\mathcal T$ and use tasks from this block in both phases.

\paragraph{Phase-E: editor update.} We fix $(\pi_{\phi_t},h_t)$ and collect rollouts $\tau(\pi_{\phi_t},h_t,x)$ on evidence batches $B_i\subset\mathcal B_t$. Each batch of trajectories is compressed into a evidence packet $s_i=\mathrm{Compress}(\{\tau(\pi_{\phi_t},h_t,x):x\in B_i\})$ of the same form as in \S\ref{sec:editor_cold_start}. We pair $B_i$ with a task-disjoint transfer batch $B_i^+$ whose trajectories are not included in $s_i$. Appendix~\ref{app:phasee} gives the batch construction, the shared baseline, and the update bundling. Conditioned on $(s_i,h_t)$, the editor samples $K$ candidate patches, each of which is independently applied to $h_t$. For a task batch $B$, define
\begin{equation}
J_B(\pi_\phi,h)=\frac{1}{|B|}\sum_{x\in B}R(\tau(\pi_\phi,h,x),x),
\qquad
\Delta_B(p)=J_B(\pi_{\phi_t},\mathrm{Apply}(h_t,p))-J_B(\pi_{\phi_t},h_t).
\label{eq:batch_gain}
\end{equation}
We score a candidate patch as
\begin{equation}
r_i(p)=
\begin{cases}
\alpha\Delta_{B_i}(p)+(1-\alpha)\Delta_{B_i^+}(p),
& \text{if $\mathcal{V}(p)=\mathcal{C}_i(p)=1$},\\
0, & \text{otherwise}.
\end{cases}
\label{eq:paired_reward}
\end{equation}
The first term measures the change on the tasks that produced $s_i$, and the second measures the change on the disjoint transfer batch. We normalize the rewards of the $K$ candidates sampled for each packet and update $\theta_t$ with GRPO \citep{shao2024deepseekmath}. Repeating this update over the round's packets yields $\theta_{t+1}$.

\paragraph{Harness update.} After the editor updates, we aggregate the round's packets into $\bar s_t^{\mathrm{train}}$ and sample candidate patches $p_t\sim H_{\theta_{t+1}}(\cdot\mid\bar s_t^{\mathrm{train}},h_t)$. Because this harness is inherited by every later round, a candidate must clear one gate beyond $\mathcal{V}$: it is installed on a copy and run for a few episodes, and only a crash disqualifies it. We take the first candidate that satisfies $\mathcal{V}(p_t)=1$ and passes this smoke test, and apply it to the current harness,
\begin{equation}
h_{t+1}=\mathrm{Apply}(h_t,p_t),
\label{eq:persistent_patch}
\end{equation}
setting $h_{t+1}=h_t$ if a fixed generation budget is exhausted without one, in which case the round has still trained $\theta$. The resulting $h_{t+1}$ is used throughout Phase-P and is passed to the next round.

\paragraph{Phase-P: policy update.} We fix $(\theta_{t+1},h_{t+1})$ and train the policy with task-native verifier rewards. Let the set of distinct harnesses available before the current update be
\begin{equation}
\Omega_t=\{h_0,h_1,\ldots,h_t\}.
\label{eq:harness_pool}
\end{equation}
Distinctness here is behavioral, so a round that installed nothing does not enlarge the pool. For each training unit with task $x\in\mathcal B_t$, we set $h=h_{t+1}$ with probability $\rho$ and otherwise sample $h$ uniformly from $\Omega_t$. The draw is weighted toward $h_{t+1}$ because that is the harness the policy will be evaluated under, while the past harnesses keep it from over-specializing to a runtime the editor will revise next round again. We generate $K$ trajectories for the fixed pair $(x,h)$, normalize their verifier rewards within the group, and update $\phi_t$ with GRPO to obtain $\phi_{t+1}$. Keeping the pair fixed within a unit is what lets that normalization compare trajectories under identical conditions, and credit is assigned per episode rather than per turn, since the verifier scores a submission and not an intermediate action. We then set $\Omega_{t+1}=\Omega_t\cup\{h_{t+1}\}$ and continue with $(\phi_{t+1},\theta_{t+1},h_{t+1})$.

\begin{algorithm}[H]
\caption{DuetHarness training procedure}
\label{alg:duetharness}
\small
\algrenewcommand{\algorithmiccomment}[1]{\hfill\textit{// #1}}
\begin{algorithmic}[1]
\Require base policy $\pi_{\phi_0}$, SFT-initialized editor $\theta_0$, initial harness $h_0$
\Require training set $\mathcal T$, rounds $T$, group size $K$
\Require paired-reward weight $\alpha$, current-harness probability $\rho$
\State $\Omega_0\gets\{h_0\}$ \Comment{history of deployed harnesses}
\For{$t=0,\ldots,T-1$}
  \State sample $\mathcal B_t\subset\mathcal T$
  \For{each $B_i\subset\mathcal B_t$} \Comment{Phase-E; $(\pi_{\phi_t},h_t)$ frozen}
    \State sample $\tau_i(x)\sim\tau(\pi_{\phi_t},h_t,x)$ for all $x\in B_i$ \Comment{rollouts}
    \State $s_i\gets\mathrm{Compress}(\{\tau_i(x)\})$ \Comment{evidence packet}
    \State sample $B_i^+\subset\mathcal B_t$ with $B_i^+\cap B_i=\emptyset$ \Comment{hidden from the editor}
    \State $p_{i,1},\ldots,p_{i,K}\sim H_{\theta_t}(\cdot\mid s_i,h_t)$
    \State compute $r_i(p_{i,k})$ by Eq.~\ref{eq:paired_reward} \Comment{paired reward}
  \EndFor
  \State $\theta_{t+1}\gets\mathrm{GRPO}(\theta_t;\{r_i(p_{i,k})\})$
  \State $\bar s_t^{\mathrm{train}}\gets\mathrm{Aggregate}(\{s_i\})$ \Comment{round-level packet}
  \State $p_t\sim H_{\theta_{t+1}}(\cdot\mid\bar s_t^{\mathrm{train}},h_t)$ \Comment{persistent patch}
  \State $h_{t+1}\gets\mathrm{Apply}(h_t,p_t)$ if $\mathcal{V}(p_t)=1$ and the smoke test passes, else $h_t$
  \For{each unit} \Comment{Phase-P; $\theta_{t+1},h_{t+1}$ frozen}
    \State $x\sim\mathrm{Unif}(\mathcal B_t)$
    \State $h\gets h_{t+1}$ w.p. $\rho$, else $h\sim\mathrm{Unif}(\Omega_t)$ \Comment{mix current and historical}
    \State $\tau_1,\ldots,\tau_K\sim\tau(\pi_{\phi_t},h,x)$
  \EndFor
  \State $\phi_{t+1}\gets\mathrm{GRPO}(\phi_t;\{R(\tau_k,x)\})$
  \State $\Omega_{t+1}\gets\Omega_t\cup\{h_{t+1}\}$
\EndFor
\State \Return $(\phi_T,\theta_T,h_T)$
\end{algorithmic}
\end{algorithm}

\section{Experiments}
\label{sec:experiments}

\subsection{Experimental Setup}
\label{sec:experimental_setup}

\paragraph{Datasets and evaluation.} We evaluate DuetHarness on three agentic benchmarks, WebShop \citep{yao2022webshop}, ALFWorld \citep{shridhar2021alfworld}, and DBBench \citep{liu2024agentbench}. WebShop is an online shop where the agent finds and buys a product matching a natural-language instruction. ALFWorld is a text household environment whose tasks require navigation, object manipulation, and multi-step execution. DBBench is a database environment whose tasks require querying and updating. We report success rate on all benchmarks. On WebShop we also report the official score, which gives partial credit for product type, attributes, options, and price. On ALFWorld we also report success by task family on the official unseen and seen splits, where All is the micro-average.

\paragraph{Baselines.} We adopt baselines of Harness-R1 \citep{shao2026harnessr1}, which evaluate Qwen3.5-9B under that work's default harness, including prompt-based agentic methods ReAct \citep{yao2023react}, Self-Refine \citep{madaan2023self}, and Reflexion \citep{shinn2023reflexion}; frontier models prompted as harness editors, including Qwen3.5-397B \citep{qwen2026qwen35}, DeepSeek-V4-Pro \citep{xu2026deepseek}, and Kimi-K2.6, each run with a vanilla policy and with a stronger fine-tuned Qwen3.5-9B policy; and Harness-R1. The $h_0$ below restates that default harness as guidance hooks defined in Appendix~\ref{app:harness}.

\paragraph{Implementation details.} The policy and the editor start from the same Qwen3.5-9B weights \citep{qwen2026qwen35} with independent rank-32 LoRA adapters. All benchmarks follow their official splits, with the official training pool partitioned into a subset for editor cold-start SFT and a disjoint subset for online RL training. The checkpoint is a policy--harness pair $(\pi_\phi,h)$, which we select on held-out validation tasks during training and freeze for testing.
Alternating training runs for at most $T=10$ rounds with $K=8$ candidate patches per packet, $\alpha=0.5$, and $\rho=0.8$. Appendices~\ref{app:splits} and~\ref{app:hparams} give the full splits and hyperparameters.

\subsection{Main Results}
\label{sec:main_results}

\begin{table*}[t]
\caption{Main results (\%) of DuetHarness on WebShop, ALFWorld, and DBBench. The best result is \bestnum{highlighted in sand} and the second-best in \secondnum{light blue}. $\Delta$ is the within-stack gain over each method's own vanilla. $^\dagger$Reflexion is evaluated with a two-trial success@2 protocol and is excluded from ranking. $^\ddagger$Policy is a stronger SFT Qwen3.5-9B rather than the vanilla one.}
\label{tab:main}
\centering
\Huge
\setlength{\tabcolsep}{3.0pt}
\resizebox{\textwidth}{!}{%
\begin{tabular}{lcccccccccc}
\toprule
\multirow{2}{*}{Method} & \multicolumn{2}{c}{WebShop} & \multicolumn{7}{c}{ALFWorld (unseen/seen)} & DBBench \\
\cmidrule(lr){2-3}\cmidrule(lr){4-10}\cmidrule(lr){11-11}
 & Score & Succ. & Pick & Look & Clean & Heat & Cool & Pick2 & All & Succ. \\
\midrule
\multicolumn{11}{l}{\textbf{Baselines}} \\
Qwen3.5-9B & 65.8 & 32.0 & \alf{66.7}{80.0} & \alf{33.3}{46.2} & \alf{9.7}{11.1} & \alf{8.7}{18.8} & \alf{9.5}{0.0} & \alf{64.7}{75.0} & \alf{29.9}{41.4} & 61.7 \\
SFT Qwen3.5-9B & 68.8 & 38.0 & \alf{\bestpart{95.8}}{\secondpart{97.1}} & \alf{77.8}{\bestpart{84.6}} & \alf{35.5}{29.6} & \alf{30.4}{25.0} & \alf{33.3}{16.0} & \alf{76.5}{91.7} & \alf{56.0}{59.3} & 59.3 \\
\midrule
\multicolumn{11}{l}{\textbf{Prompt-based agentic methods}} \\
ReAct & 66.8 & 37.4 & \alf{83.3}{88.6} & \alf{50.0}{61.5} & \alf{19.4}{11.1} & \alf{21.7}{25.0} & \alf{19.0}{0.0} & \alf{82.4}{66.7} & \alf{43.3}{44.3} & 60.0 \\
Self-Refine & 61.7 & 29.0 & \alf{66.7}{82.9} & \alf{50.0}{23.1} & \alf{9.7}{0.0} & \alf{30.4}{25.0} & \alf{14.3}{4.0} & \alf{\secondpart{94.1}}{66.7} & \alf{40.3}{37.9} & 58.3 \\
Reflexion$^\dagger$ & 61.2 & 43.6 & \alf{91.7}{97.1} & \alf{77.8}{61.5} & \alf{29.0}{22.2} & \alf{30.4}{31.2} & \alf{14.3}{20.0} & \alf{94.1}{95.8} & \alf{53.0}{57.9} & 67.7 \\
\midrule
\multicolumn{11}{l}{\textbf{Frontier models as harness editors (and with a stronger fine-tuned policy$^\ddagger$)}} \\
Qwen3.5-397B & 66.5 & 37.2 & \alf{70.8}{82.9} & \alf{50.0}{53.8} & \alf{6.5}{25.9} & \alf{8.7}{12.5} & \alf{4.8}{0.0} & \alf{64.7}{62.5} & \alf{31.3}{42.9} & 60.3 \\
Qwen3.5-397B$^\ddagger$ & 66.3 & 38.6 & \alf{\bestpart{95.8}}{\secondpart{97.1}} & \alf{77.8}{\bestpart{84.6}} & \alf{29.0}{25.9} & \alf{26.1}{25.0} & \alf{23.8}{12.0} & \alf{88.2}{83.3} & \alf{53.7}{56.4} & 59.3 \\
DeepSeek-V4-Pro & 66.2 & 36.8 & \alf{70.8}{85.7} & \alf{66.7}{38.5} & \alf{9.7}{7.4} & \alf{0.0}{18.8} & \alf{4.8}{0.0} & \alf{64.7}{75.0} & \alf{32.8}{41.4} & 62.3 \\
DeepSeek-V4-Pro$^\ddagger$ & 67.2 & 38.0 & \alf{\bestpart{95.8}}{\secondpart{97.1}} & \alf{\bestpart{100}}{\bestpart{84.6}} & \alf{35.5}{29.6} & \alf{17.4}{25.0} & \alf{33.3}{8.0} & \alf{88.2}{87.5} & \alf{58.2}{57.1} & 63.3 \\
Kimi-K2.6 & 66.0 & 38.2 & \alf{70.8}{88.6} & \alf{50.0}{53.8} & \alf{6.5}{14.8} & \alf{21.7}{12.5} & \alf{9.5}{0.0} & \alf{58.8}{62.5} & \alf{33.6}{42.1} & 61.7 \\
Kimi-K2.6$^\ddagger$ & 66.7 & 39.8 & \alf{\bestpart{95.8}}{\secondpart{97.1}} & \alf{77.8}{\bestpart{84.6}} & \alf{35.5}{29.6} & \alf{17.4}{25.0} & \alf{28.6}{8.0} & \alf{47.1}{91.7} & \alf{49.3}{57.9} & 61.3 \\
\midrule
\multicolumn{11}{l}{\textbf{Learned harness editors}} \\
Harness-R1 & 69.0 & \secondnum{41.0} & \alf{\secondpart{91.7}}{82.9} & \alf{55.6}{69.2} & \alf{45.2}{29.6} & \alf{52.2}{18.8} & \alf{23.8}{4.0} & \alf{41.2}{58.3} & \alf{52.2}{45.7} & \secondnum{65.0} \\
$\Delta$ & $+3.2$ & $+9.0$ & $+25.0$/$+2.9$ & $+22.2$/$+23.1$ & $+35.5$/$+18.5$ & $+43.5$/$+0.0$ & $+14.3$/$+4.0$ & $-23.5$/$-16.7$ & $+22.4$/$+4.3$ & $+3.3$ \\
Harness-R1$^\ddagger$ & \secondnum{69.6} & 40.0 & \alf{87.5}{\bestpart{100}} & \alf{\secondpart{88.9}}{\secondpart{76.9}} & \alf{\secondpart{71.0}}{\secondpart{66.7}} & \alf{\secondpart{60.9}}{\secondpart{43.8}} & \alf{\secondpart{90.5}}{24.0} & \alf{70.6}{\secondpart{95.8}} & \alf{\secondpart{77.6}}{\secondpart{70.7}} & 64.7 \\
$\Delta^\ddagger$ & $+0.8$ & $+2.0$ & $-8.3$/$+2.9$ & $+11.1$/$-7.7$ & $+35.5$/$+37.1$ & $+30.5$/$+18.8$ & $+57.2$/$+8.0$ & $-5.9$/$+4.1$ & $+21.6$/$+11.4$ & $+5.4$ \\
\midrule
\multicolumn{11}{l}{\textbf{Ours}} \\
Qwen3.5-9B + $h_0$ & 47.8 & 22.2 & \alf{54.2}{74.3} & \alf{61.1}{69.2} & \alf{25.8}{25.9} & \alf{17.4}{25.0} & \alf{38.1}{\secondpart{28.0}} & \alf{70.6}{58.3} & \alf{41.8}{47.9} & 59.0 \\
DuetHarness & \bestnum{74.0} & \bestnum{45.8} & \alf{\bestpart{95.8}}{\bestpart{100}} & \alf{\bestpart{100}}{69.2} & \alf{\bestpart{90.3}}{\bestpart{96.3}} & \alf{\bestpart{91.3}}{\bestpart{62.5}} & \alf{\bestpart{95.2}}{\bestpart{92.0}} & \alf{\bestpart{100}}{\bestpart{100}} & \alf{\bestpart{94.8}}{\bestpart{90.7}} & \bestnum{66.0} \\
$\Delta$ & $+26.2$ & $+23.6$ & $+41.6$/$+25.7$ & $+38.9$/$+0.0$ & $+64.5$/$+70.4$ & $+73.9$/$+37.5$ & $+57.1$/$+64.0$ & $+29.4$/$+41.7$ & $+53.0$/$+42.8$ & $+7.0$ \\
\bottomrule
\end{tabular}%
}
\end{table*}

Table~\ref{tab:main} reports held-out test performance.
We highlight three findings:

\textbf{DuetHarness leads on all benchmarks, independent of starting-harness strength.}
On WebShop it reaches 74.0 score and 45.8\% success rate, above the strongest prior entries of 69.6 and 41.0\%; and on ALFWorld 94.8\% / 90.7\% unseen/seen success, above the strongest prior Harness-R1$^\ddagger$ of 77.6\% / 70.7\%, while 66.0\% success on DBBench, only 1.0\% above the second-best Harness-R1 of 65.0\%, yet $+7.0\%$ over its own vanilla. Although $h_0$ already leads the default harness on ALFWorld (41.8\% / 47.9\% vs.\ 29.9\% / 41.4\%), it is the weakest starting point on WebShop (22.2\% vs.\ 32.0\%) and also trails the default on DBBench (59.0\% vs.\ 61.7\%), so the final ranking is not determined by the initial harness strength.

\textbf{Alternation gains more than editing a harness against a frozen policy.}
Relative to its own vanilla, DuetHarness gains $+23.6\%$ / $+26.2$ on WebShop success/score, $+53.0\%$ / $+42.8\%$ on ALFWorld unseen/seen, and $+7.0\%$ on DBBench. One-sided harness editing gains much less. Harness-R1 improves $+9.0\%$ / $+3.2$, $+22.4\%$ / $+4.3\%$, and $+3.3\%$ to the untrained vanilla, and only $+2.0\%$ / $+0.8$, $+21.6\%$ / $+11.4\%$, and $+5.4\%$ to the SFT policy. A frozen policy cannot improve, so a better harness only assists the same weaker agent.
Prompted frontier editors stay near those vanillas and can even regress. These models are prompted rather than trained as harness editors, so they often emit illegal patches that the validator rejects. DuetHarness lifts above limits by training the editor and the policy alternately.

\textbf{DuetHarness sharply raises success on the long-horizon families that start hardest.}
On ALFWorld, the long-horizon families Clean, Heat, and Cool start hardest under $h_0$, at only 25.8\% / 25.9\%, 17.4\% / 25.0\%, and 38.1\% / 28.0\%. They need a locate--transform--place chain, and $h_0$ only hints after an illegal command has already spent a step. DuetHarness lifts them to 90.3\% / 96.3\%, 91.3\% / 62.5\%, and 95.2\% / 92.0\%. Alternation lets the editor write hooks that send the agent to the right place before a transform and refuse illegal commands, while Phase-P trains the policy to follow them. Other methods remain weak here, since a frozen policy cannot learn the same chain.

\subsection{Ablation Studies}
\label{sec:ablation}

To determine whether DuetHarness benefits from genuine two-sided co-optimization, we conduct ablation studies on \rev{all three benchmarks} about \rev{three} aspects of DuetHarness: 1) which side learns and whether the two sides alternate, 2) which mechanisms stabilize the alternating loop, \rev{and 3) whether a stronger frozen proposer can replace a learned editor}. We therefore compare against policy-only, editor-only, sequential (E$\to$P), and frozen-editor variants, and separately remove either term of the paired editor reward\rev{. We further replace the frozen editor with a much stronger frozen proposer}. All variants use the same experimental settings as the main experiments. Table~\ref{tab:ablation} reports the average of three repeated experimental runs, \rev{Table~\ref{tab:strong-proposer} reports the comparison with the stronger frozen proposer,} and Appendix~\ref{app:ablation} defines each variant precisely.

\begin{table}[t]
\centering
\footnotesize
\setlength{\tabcolsep}{4pt}
\caption{Ablation results (\%) \rev{on all three benchmarks with standard deviations as subscripts}.}
\label{tab:ablation}
\begin{tabular}{@{}lccccc@{}}
\toprule
 & \multicolumn{2}{c}{WebShop} & \multicolumn{2}{c}{\rev{ALFWorld}} & \rev{DBBench} \\
\cmidrule(lr){2-3}\cmidrule(lr){4-5}\cmidrule(lr){6-6}
Variant & Score & Succ. & \rev{Unseen} & \rev{Seen} & \rev{Succ.} \\
\midrule
Qwen3.5-9B + $h_0$ & \rev{47.0}\sd{1.3} & \rev{22.8}\sd{1.0} & \rev{41.8}\sd{2.0} & \rev{47.9}\sd{3.0} & \rev{59.0}\sd{0.5} \\
\midrule
\multicolumn{6}{@{}l@{}}{\emph{Which sides learn, and whether they alternate}} \\
\quad Policy-only ($h\equiv h_0$) & 70.1\sd{1.5} & 38.6\sd{1.3} & \rev{76.1}\sd{2.5} & \rev{76.4}\sd{2.3} & \rev{61.9}\sd{0.8} \\
\quad Editor-only ($\pi_\phi\equiv\pi_{\phi_0}$) & 55.8\sd{2.4} & 27.4\sd{3.2} & \rev{74.5}\sd{0.8} & \rev{74.5}\sd{1.2} & \rev{59.5}\sd{1.0} \\
\quad Sequential (E$\to$P) & 70.5\sd{0.6} & 40.0\sd{0.8} & \rev{84.1}\sd{1.4} & \rev{80.0}\sd{1.2} & \rev{64.2}\sd{0.6} \\
\quad Frozen editor (patches from $\theta_0$) & 56.8\sd{3.9} & 18.6\sd{4.3} & \rev{43.3}\sd{1.6} & \rev{50.0}\sd{3.8} & \rev{56.3}\sd{0.3} \\
\midrule
\multicolumn{6}{@{}l@{}}{\emph{Mechanisms for two-sided optimization}} \\
\quad w/o transfer batch ($\alpha=1$) & 71.9\sd{1.2} & 43.6\sd{0.9} & \rev{85.6}\sd{0.8} & \rev{83.3}\sd{0.8} & \rev{64.5}\sd{0.2} \\
\quad w/o evidence batch ($\alpha=0$) & 69.7\sd{1.0} & 40.2\sd{0.7} & \rev{81.5}\sd{1.0} & \rev{80.4}\sd{1.2} & \rev{60.5}\sd{0.3} \\
\midrule
DuetHarness & \textbf{\rev{74.3}}\sd{0.8} & \textbf{\rev{46.0}}\sd{0.6} & \rev{\textbf{93.6}}\sd{3.5} & \rev{\textbf{88.8}}\sd{2.2} & \rev{\textbf{66.0}}\sd{0.7} \\
\bottomrule
\end{tabular}
\vspace{-6pt}
\end{table}
\textbf{Two-sided learning and alternation are both necessary.}
On WebShop, \textbf{policy-only} reaches 38.6\% success rate, above the untrained \rev{22.8}\% baseline but below the full DuetHarness' \rev{46.0}\%, and \textbf{editor-only} similarly reaches 27.4\%, indicating neither side is sufficient on its own. \textbf{Sequential (E$\to$P)} trains learners of both sides, yet runs all editor updates against the initial policy before any policy training, and reaches 40.0\% success at 70.5 score, \rev{6.0}\% and \rev{3.8} below DuetHarness. A harness fitted to the initial policy can still support later policy training, but alternation recovers additional success and shaped return after the policy has moved. \textbf{Frozen editor} keeps the alternating schedule but never updates the editor, dropping to 18.6\%, below even the untrained \rev{22.8}\% and far below policy-only at 38.6\%. This demonstrates a fixed editor that still writes patches can make the runtime worse than leaving $h_0$ unchanged, so the editor has to keep learning as the policy moves. \rev{The same pattern holds on ALFWorld and DBBench, where every ablation falls below DuetHarness and freezing the editor again leaves the agent near or below $h_0$.}

\textbf{Transfer-aware rewards stabilize co-optimization.}
On WebShop, removing the \textbf{transfer batch} ($\alpha=1$) and the \textbf{evidence batch} ($\alpha=0$) reduces success from \rev{46.0}\% to 43.6\% and 40.2\%, respectively. The two reward ablations expose complementary failure modes, in that the former encourages overfitting to the observed failures, whereas the latter removes direct credit for repairing them. Together, these results support balancing targeted repair with cross-task transfer.

\begin{wraptable}{r}{0.50\textwidth}
\vspace{-12pt}
\centering
\footnotesize
\setlength{\tabcolsep}{4pt}
\caption{\rev{Frozen proposers versus the learned editor (\%) on the WebShop held-out test set.}}
\label{tab:strong-proposer}
\begin{tabular}{@{}lcc@{}}
\toprule
\rev{Variant} & \rev{Score} & \rev{Succ.} \\
\midrule
\rev{Frozen editor ($\theta_0$)} & \rev{56.8} & \rev{18.6} \\
\rev{Frozen Qwen3.8-Max (best-of-8)} & \rev{66.8} & \rev{41.2} \\
\rev{DuetHarness} & \rev{\textbf{74.3}} & \rev{\textbf{46.0}} \\
\bottomrule
\end{tabular}
\vspace{-6pt}
\end{wraptable}
\rev{\textbf{A learned editor outperforms a stronger frozen proposer.}
In Table~\ref{tab:strong-proposer}, we replace $\theta_0$ with a strong proposer, Qwen3.8-Max, and, in each round, select the best of $K=8$ candidates by paired reward instead of the first one that passes the smoke test, which gives the frozen proposer its strongest setting since it cannot learn from the reward. It reaches 41.2\% success, still 4.8\% below DuetHarness, mainly because it keeps producing invalid patches without learning the patch interface. DuetHarness needs no such re-ranking, since Phase-E already trains the editor with the paired reward, and re-ranking would hand patch selection back to an external search, add inference cost, and risk overfitting to a small batch.}

\subsection{Analysis}
\label{sec:analysis}

\begin{wrapfigure}{r}{0.47\textwidth}
\vspace{-40pt}
\centering
\includegraphics[width=\linewidth]{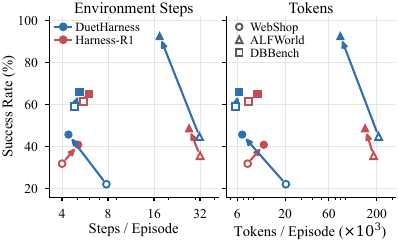}
\caption{Success rate vs.\ cost.}
\label{fig:effort}
\vspace{-8pt}
\end{wrapfigure}
\textbf{DuetHarness improves success with lower cost.}
Figure~\ref{fig:effort} shows the trade-off relative to each method's vanilla baseline, with full numbers in Table~\ref{tab:effort}. DuetHarness is more successful and cheaper than Harness-R1 on all three benchmarks, cutting steps/tokens on WebShop ($-44\%/-67\%$) and ALFWorld ($-45\%/-62\%$), with only a small cost increase on DBBench ($+8\%/+11\%$). Harness-R1 yields smaller savings on ALFWorld and higher costs on WebShop and DBBench. The key is that DuetHarness learns harnesses that reduce wasted search and then trains the policy to exploit them, improving both success and efficiency. The following \rev{two} analyses expand this account, tracing which failures the harness removes and how the policy comes to follow the new hooks.

\textbf{The learned harness removes procedural failures, leaving instruction-matching errors.}
Table~\ref{tab:failures} in Appendix~\ref{app:results} shows that DuetHarness nearly eliminates abandoned episodes. On WebShop, non-submissions fall from 128 under $h_0$ to 2. On ALFWorld, they drop from 151 to 20, while illegal commands fall from 5.4 to 1.7 per episode. WebShop failures therefore shift from operating the environment to matching the instruction. Among completed purchases, missing required options fall from 49.2\% to 30.1\%, while attribute and price errors rise slightly because many more episodes now reach checkout.

\textbf{DuetHarness works through policy--harness co-adaptation.}
Figure~\ref{fig:process} tracks validation performance after each Phase-E and Phase-P update alongside the learned hooks. On WebShop, 8 of 10 Phase-E updates reduce success, while 9 of 10 Phase-P updates recover it, showing that harness changes become useful only after the policy adapts. The editor also evolves the harness itself, replacing the generic \texttt{unrecognised} hint in $h_0$ with guards that block or rewrite wasted actions and revising earlier hooks over time. ALFWorld shows the same pattern more mildly, with only 2 of 9 Phase-E updates reducing success. Appendix~\ref{app:process} provides the full traces and hook-level analysis.

\subsection{\texorpdfstring{\rev{Equilibrium Analysis}}{Equilibrium Analysis}}
\label{sec:probe}

\begin{table}[t]
\centering
\footnotesize
\setlength{\tabcolsep}{6pt}
\caption{\rev{Residual gain after freezing either side of the retained pair on WebShop. $J_0$ and $J_3$ are validation scores before and after three frozen-side rounds.}}
\label{tab:probe-strong}
\begin{tabular}{@{}llccc@{}}
\toprule
\rev{Setting} & \rev{Frozen side} & \rev{$J_0$} & \rev{$J_3$} & \rev{Residual} \\
\midrule
\multirow{2}{*}{\rev{First passing}} & \rev{Harness} & \rev{0.727} & \rev{0.739} & \rev{$+0.012$} \\
 & \rev{Policy} & \rev{0.727} & \rev{0.615} & \rev{$0$} \\
\midrule
\multirow{2}{*}{\rev{Best-of-8}} & \rev{Harness} & \rev{0.728} & \rev{0.730} & \rev{$+0.002$} \\
 & \rev{Policy} & \rev{0.728} & \rev{0.662} & \rev{$0$} \\
\bottomrule
\end{tabular}
\end{table}
As formalized in \S\ref{sec:formulation}, the alternating updates are approximate best responses and therefore need not reach a Nash equilibrium of Eq.~\ref{eq:mutual_br}. To check the pair retained for testing, we freeze one side at a time on WebShop and continue the same operator for three rounds. Holding the harness fixed, further policy training moves the score only from 0.727 to 0.739. Holding the policy fixed, further harness edits yield no positive residual, and the score falls to 0.615. The remaining unilateral gains are negligible, so we regard the pair as an empirical Nash under this operator. Appendix~\ref{app:br-probe} reports the protocol and the per-round results. \rev{To test the pair under a stronger harness operator, we also apply the probe to the pair retained by a DuetHarness variant that installs the best of $K=8$ candidates by paired reward in each round, instead of the first one that passes the smoke test. As shown in Table~\ref{tab:probe-strong}, the harness score falls less than with the first passing patch (0.662 vs.\ 0.615), but the stronger operator still finds no improvement, and the policy residual is only $+0.002$. Both residuals therefore remain negligible under this stronger operator as well. This further verifies that the learned pair is close to an empirical equilibrium, where neither side can gain much from a unilateral update.}

\section{Conclusion}
\label{sec:conclusion}

We introduced \textbf{DuetHarness}, which casts policy--harness co-optimization as a common-payoff game and alternates updates toward mutual best response rather than a joint optimum.
Phase-E freezes the policy while an editor revises the runtime from rollout evidence, scoring each patch on the motivating failures and a hidden transfer batch; Phase-P freezes the editor while the policy trains under the updated harness and a historical pool.
On three agentic benchmarks with Qwen3.5-9B, DuetHarness outperforms the corresponding vanilla agent and strong baselines, and finishes episodes in fewer steps and tokens.
Ablations attribute the gains to alternation. Training either side alone, or the editor before the policy, falls short, and freezing the editor can leave the runtime worse than it started.

\textbf{Limitations.}
We currently evaluate a single 9B backbone on three benchmarks and will extend to more backbones, benchmarks, and multi-seed runs.
The editor is confined to a fixed hook schema, and the updates are approximate best responses rather than a Nash solver.

\bibliography{iclr2027_conference}
\bibliographystyle{iclr2027_conference}

\appendix

\section{Harness Runtime and Hook Interface}
\label{app:harness}

All benchmarks share this runtime, including the episode loop, the hooks, the sandbox, and the patch schema. They differ only in a small fixed \emph{adapter} that says how an action is written and what an observation looks like. The editor cannot change the adapter.

\paragraph{Episode lifecycle.} Before the first decision, \texttt{on\_episode\_start} fires and whatever it returns is added to the system message for the rest of the episode. Each turn then fires \texttt{on\_before\_decision}, samples an action from the model, fires \texttt{on\_before\_action} (plus \texttt{on\_before\_commit} if the action submits), runs the action, and fires \texttt{on\_after\_feedback} to set up what the model reads next. The episode stops when the environment ends it, the step budget runs out, or the environment ignores too many actions in a row.

\paragraph{Hooks.} A hook is a small function, \texttt{hook(ctx, nb)}. The first argument holds what the model itself could see at that moment, including the instruction, the action it just proposed, the current observation, a short history of what it has done and how the environment reacted, the remaining budget, and the current parameters. The second is a scratch dictionary shared by every hook in the episode. It is the harness's memory, and a hook can use it to recall information on a later turn.

A hook returns either nothing or one effect its location allows (Table~\ref{tab:hooks}). If it returns something we do not recognise, raises an error, or runs too long, we drop the result, record a failure, and carry on, so a bad patch makes the harness worse without crashing the run. Budgets are the one thing a hook cannot touch: they move only through the range-checked \texttt{set\_param}.

\begin{table}[h]
\caption{Where hooks can be installed, and what each one is allowed to return. \texttt{inject\_guidance} adds text for the model to read; \texttt{transform\_context} swaps in a different observation; \texttt{normalize\_action} rewrites the action the model chose; \texttt{block\_and\_reprompt} refuses it and asks again without spending an environment step. WebShop and DBBench have all five locations, ALFWorld the first four.}
\label{tab:hooks}
\centering
\small
\setlength{\tabcolsep}{4pt}
\begin{tabular}{>{\raggedright\arraybackslash}p{0.26\linewidth}
                >{\raggedright\arraybackslash}p{0.30\linewidth}
                >{\raggedright\arraybackslash}p{0.36\linewidth}}
\toprule
Hook & When it runs & Permitted effects \\
\midrule
\texttt{on\_episode\_start} & Once, before the first decision & \texttt{inject\_guidance} \\
\texttt{on\_before\_decision} & Before each model call & \texttt{inject\_guidance}, \texttt{transform\_context} \\
\texttt{on\_before\_action} & Before environment execution & \texttt{normalize\_action}, \texttt{block\_and\_reprompt} \\
\texttt{on\_after\_feedback} & After non-terminal feedback & \texttt{inject\_guidance}, \texttt{transform\_context} \\
\texttt{on\_before\_commit} & Before an irreversible submission & \texttt{normalize\_action}, \texttt{block\_and\_reprompt} \\
\bottomrule
\end{tabular}
\end{table}

\paragraph{Tunable parameters.} \texttt{set\_param} retunes the five parameters in Table~\ref{tab:params} within per-benchmark ranges, above which sit ceilings no patch can lift: 30 steps on WebShop, 50 on ALFWorld, 20 on DBBench, and 8 refusals on all three. ALFWorld gets more room because its episodes are longer and because every observation there ends with the list of commands the simulator accepts, which \texttt{max\_obs\_chars} must not cut off. DBBench stays tighter because a successful episode is a short inspect--query--commit loop, so a larger step budget mostly buys more retries of the same statement.

\begin{table}[h]
\caption{The five tunable parameters, shown as range followed by default. Setting the streak guard to zero turns it off.}
\label{tab:params}
\centering
\footnotesize
\setlength{\tabcolsep}{4pt}
\resizebox{\linewidth}{!}{%
\begin{tabular}{@{}lccc>{\raggedright\arraybackslash}p{0.24\linewidth}@{}}
\toprule
Parameter & WebShop & ALFWorld & DBBench & Meaning \\
\midrule
\texttt{max\_steps} & $[4,30]$, 15 & $[4,50]$, 50 & $[4,20]$, 20 & Environment steps per episode \\
\texttt{max\_obs\_chars} & $[200,8000]$, 2000 & $[2400,12000]$, 4000 & $[200,8000]$, 2000 & Observation truncation length \\
\texttt{max\_history\_turns} & $[1,30]$, 30 & $[1,50]$, 50 & $[1,20]$, 20 & Turns replayed into the prompt \\
\texttt{max\_blocks} & $[0,8]$, 3 & $[0,8]$, 3 & $[0,8]$, 3 & Refusals a harness may spend \\
\begin{tabular}[t]{@{}l@{}}\texttt{max\_unrecognised\_}\\\texttt{streak}\end{tabular} & $[0,10]$, 3 & $[0,10]$, 3 & $[0,10]$, 3 & Consecutive ignored actions before abandonment \\
\bottomrule
\end{tabular}%
}
\end{table}

\paragraph{Execution sandbox.} We check and compile every hook body under a restricted subset of Python: one entry function plus a few helpers, no imports, no file or network access, no reflection, and no unbounded loops. A hook gets basic maths, regular expressions, and a string-similarity helper. Source length and per-call runtime are capped and nothing random is available, so the same harness over the same batch gives the same trajectories.

\paragraph{Information boundary.} We build the hook's context field by field, so none of the grader's data reaches a hook. WebShop never exposes the target product, required options, or parsed price limit. ALFWorld never exposes the expert walkthrough or goal parameters. DBBench never exposes the gold SQL, gold answer, or table hash. No benchmark exposes a task id or a per-step reward. Some of the same information is already in the instruction the model reads, including the price limit in words, the object and where it belongs, and the columns a question names. A hook may parse that text. We also reject any WebShop hook whose source contains a product id, since a hook like that has memorised one answer.

\paragraph{The initial harness $h_0$.} All three benchmarks start with the same three guidance-only hooks, under identifiers shared across benchmarks so that an ablation deleting one deletes the same idea on any of them. The three hooks are a strategy note at \texttt{on\_episode\_start}, a nudge at \texttt{on\_before\_decision} when the budget runs low or the observation stops changing, and a note at \texttt{on\_after\_feedback} when the environment ignores an action. Each helps and each has obvious gaps. WebShop's never checks the product options or the price. ALFWorld's never tracks which places have been searched. DBBench's never checks that a query was run before commit. The three are kept roughly equally strong. Every $h_0$ hook is written in the editor's own sandboxed subset.

\section{Patch Schema and Legality Checks}
\label{app:patch}

\paragraph{Schema.} The editor produces a patch as a JSON object: an optional description, plus a list of one to eight actions applied in order. Table~\ref{tab:patchops} lists the four kinds of action. All benchmarks use the same schema.

\begin{table}[h]
\caption{The four kinds of action a patch can contain, and the fields each one takes.}
\label{tab:patchops}
\centering
\small
\begin{tabular}{ll}
\toprule
Operation & Fields \\
\midrule
\texttt{add\_hook} & hook location, hook body, optional identifier \\
\texttt{replace\_hook} & identifier of an installed hook, new body, optional new location \\
\texttt{delete\_hook} & identifier of an installed hook \\
\texttt{set\_param} & parameter name, value \\
\bottomrule
\end{tabular}
\end{table}

\paragraph{The predicate $\mathcal{V}$.} All of these checks run before we execute a single episode. A patch is legal when:

\begin{enumerate}
\item the JSON is well formed and carries no more than eight actions;
\item every action is one we recognise and one the current configuration allows;
\item every hook body targets a real hook location and compiles in the sandbox of Appendix~\ref{app:harness};
\item every identifier it names refers to a hook that exists;
\item every \texttt{set\_param} value is in range; and
\item the patched harness actually behaves differently from the one it started from.
\end{enumerate}

The last check is there because a patch can be legal action by action and still do nothing, for instance by setting a parameter to the value it already has.

If any action fails, we throw the whole patch away, legal actions included. It scores zero and is never installed.

\section{Evidence Packet}
\label{app:packet}

A packet $s_i$ is a short summary of one batch of episodes run under one harness. We cannot show the editor the raw trajectories: they are far too long, and they live on an object that also holds the grader's fields. So we build the packet by copying in only the fields we name.

\paragraph{What the editor cannot see.} Reward, success, and the grader's breakdown are not in the packet. They are also not used to build it. That second part matters: if we picked the excerpts by looking at which episodes failed, the choice of excerpts would tell the editor the answer as clearly as printing the reward would. This costs us something real. An episode that confidently bought the wrong product looks fine from the inside, and the packet cannot flag it. Whether a patch fixes episodes like that is decided by the paired reward of Eq.~\ref{eq:paired_reward}, which reruns both batches under the patched harness.

\paragraph{Contents.} The packet says which harness produced the batch and counts how the episodes ended, then reports three things: signals averaged over the batch, what each installed hook did, and a handful of excerpts. All benchmarks report turns, environment steps, and how many actions were ignored, refused, or repeated. Each adapter adds its own, such as searches and clicks on WebShop, or moves, pickups, and the commands that burn a step without changing the room on ALFWorld. For every hook we report how often it fired and how often it failed, which is what the editor needs in order to rewrite or delete a hook it installed earlier.

\paragraph{Compression.} We pick excerpts round-robin across the ways episodes ended, so one common failure cannot crowd out the rest, and within each group we rank them by a score built from the same signals the model could see, weighting hardest the episodes that never got far enough to finish the task. A packet holds at most eight excerpts of twelve turns each and stays under about 6{,}000 tokens. Observations get different amounts of space depending on their kind, so a WebShop product page survives nearly intact while a page of search results is cut short. We replace product ids with per-packet aliases like \texttt{[PRODUCT\_1]}, which still shows the editor when the model kept going back to the same product but leaves nothing it could hard-code.

\paragraph{Aggregate packet.} A Phase-E round produces one packet per evidence batch. The persistent-patch step of \S\ref{sec:alternating_learning} works from the pool of them, $\bar s_t^{\mathrm{train}}$. It has the same layout, so the editor sees one format throughout; the counts are pooled over the whole round, and the excerpts are drawn round-robin across the batches.

\section{Editor Prompt and Response Protocol}
\label{app:prompt}

One prompt is shared verbatim by demonstration collection, online Phase-E sampling, and evaluation. It is generated from the definitions it constrains (the hook table, the sandbox limits, the patch schema, and the benchmark's parameter ranges). We reproduce the WebShop system prompt in full below, then the ALFWorld and DBBench passages that differ.

\subsection{Editor system prompt}

\begin{tcolorbox}[promptstyle, title={Editor System Prompt (WebShop)}]
You are the harness editor for a text-based shopping agent.

A \emph{harness} is the runtime wrapped around a fixed language-model policy: it decides what the policy reads before each decision, may rewrite or refuse the action the policy chose, and controls the step and context budgets. The policy itself is frozen and will not be retrained. Your only lever is the harness, and your job is to make the same policy shop better by editing it.

You will be shown evidence from a batch of episodes run under the current harness. Read it for the \emph{pattern}---what goes wrong repeatedly, and at which point in an episode---then emit one patch that addresses it. Your patch is scored by rerunning that batch, and a second batch of tasks you were never shown, under the patched harness. Only a change that helps on both is worth anything.

\textbf{\#\# The store}

The policy acts with \texttt{search[query]} and \texttt{click[button text]}. Only the search page has a search bar. On a results page a product is opened by its id. \texttt{Buy Now} exists only on a product page and ends the episode. An action naming a button that is not on the current page is silently ignored: the page does not change and the attempt still costs a step.

One property of this store matters more than any other and is easy to miss: \textbf{a product page never shows which variant is currently selected}. Clicking \texttt{black} on a page offering \texttt{black} and \texttt{white} returns a page whose text is identical to the one before. Neither the policy nor a hook can read the selection off the page; the only record is \texttt{ctx['history']['actions']}.

\textbf{\#\# Your action space}

A patch is a JSON object with an optional \texttt{description} and a list of \texttt{actions} (at most 8). Four action types exist:

\begin{itemize}[leftmargin=12pt, itemsep=1pt, topsep=0pt, before=\raggedright]
    \item \texttt{\{"type": "add\_hook", "hook": "<hook point>", "hook\_id": "<your id>", "code": "<python>"\}}
    \item \texttt{\{"type": "replace\_hook", "hook\_id": "<an installed id>", "code": "<python>"\}}
    \item \texttt{\{"type": "delete\_hook", "hook\_id": "<an installed id>"\}}
    \item \texttt{\{"type": "set\_param", "key": "<parameter>", "value": <number>\}}
\end{itemize}

Enabled in this configuration: \texttt{add\_hook}, \texttt{delete\_hook}, \texttt{replace\_hook}, \texttt{set\_param}.

\textbf{\#\# Hook points}

The five hook points, when each runs, and what it may return:

\textbf{\texttt{on\_episode\_start}} --- runs once, before the first decision. Whatever it injects is folded into the system message and stays visible for the whole episode.
\begin{itemize}[leftmargin=12pt, itemsep=1pt, topsep=0pt, before=\raggedright]
    \item \texttt{\{"kind": "inject\_guidance", "message": "<text shown to the policy>"\}}
\end{itemize}

\textbf{\texttt{on\_before\_decision}} --- runs before every sampled action, after the previous observation is in hand. This is the only place that can rewrite what the policy is about to read.
\begin{itemize}[leftmargin=12pt, itemsep=1pt, topsep=0pt, before=\raggedright]
    \item \texttt{\{"kind": "inject\_guidance", "message": "<text shown to the policy>"\}}
    \item \texttt{\{"kind": "transform\_context", "observation": "<replacement observation text>"\}}
\end{itemize}

\textbf{\texttt{on\_before\_action}} --- runs after the action is parsed, before it reaches the store. It can rewrite the action or refuse it and make the policy answer again.
\begin{itemize}[leftmargin=12pt, itemsep=1pt, topsep=0pt, before=\raggedright]
    \item \texttt{\{"kind": "block\_and\_reprompt", "message": "<why, and what to do instead>"\}}
    \item \texttt{\{"kind": "normalize\_action", "action": "search[...] or click[...]"\}}
\end{itemize}

\textbf{\texttt{on\_after\_feedback}} --- runs after the store responds, before the next decision is prepared. It sees the outcome of the action that just ran.
\begin{itemize}[leftmargin=12pt, itemsep=1pt, topsep=0pt, before=\raggedright]
    \item \texttt{\{"kind": "inject\_guidance", "message": "<text shown to the policy>"\}}
    \item \texttt{\{"kind": "transform\_context", "observation": "<replacement observation text>"\}}
\end{itemize}

\textbf{\texttt{on\_before\_commit}} --- runs only for \texttt{click[Buy Now]}, the irreversible action that ends the episode and submits the product. It runs after \texttt{on\_before\_action}.
\begin{itemize}[leftmargin=12pt, itemsep=1pt, topsep=0pt, before=\raggedright]
    \item \texttt{\{"kind": "block\_and\_reprompt", "message": "<why, and what to do instead>"\}}
    \item \texttt{\{"kind": "normalize\_action", "action": "search[...] or click[...]"\}}
\end{itemize}

Returning \texttt{None} means the hook stays out of the way this turn, which is the right answer most of the time: a hook that speaks every turn drowns out the turn where it mattered.

\textbf{\#\# How the hooks work together}

Treat a patch as a small runtime program rather than a single rule. One intervention usually reads best split across the lifecycle, with each hook owning one part of it:

\begin{itemize}[leftmargin=12pt, itemsep=1pt, topsep=0pt]
    \item \texttt{on\_episode\_start} --- one short reusable instruction, or the initial \texttt{nb} flags.
    \item \texttt{on\_after\_feedback} --- update \texttt{nb} from what the page just showed. Prefer updating \texttt{nb} here over emitting an effect.
    \item \texttt{on\_before\_decision} --- a deduplicated soft hint, once \texttt{nb} says the next subgoal is clear.
    \item \texttt{on\_before\_action} and \texttt{on\_before\_commit} --- a hard block or rewrite, and only where the condition is narrow.
\end{itemize}

Splitting it that way also keeps each block short, which matters more than it looks: the code travels as a JSON string, and one unmatched bracket in a long block costs the entire patch.

An episode moves through recognisable stages---searching, reading a results page, inspecting a product, selecting options, checking the instruction's price ceiling, buying. Naming the stage in \texttt{nb} and advancing it in \texttt{on\_after\_feedback} is usually what lets a later hook fire at one moment and stay quiet everywhere else.

\textbf{\#\# Parameters}

Tunable parameters, with the range \texttt{set\_param} accepts:

\begin{itemize}[leftmargin=12pt, itemsep=1pt, topsep=0pt]
    \item \texttt{max\_steps}: int in [4, 30], currently defaults to 15
    \item \texttt{max\_obs\_chars}: int in [200, 8000], currently defaults to 2000
    \item \texttt{max\_history\_turns}: int in [1, 30], currently defaults to 30
    \item \texttt{max\_blocks}: int in [0, 8], currently defaults to 3
    \item \texttt{max\_unrecognised\_streak}: int in [0, 10], currently defaults to 3
\end{itemize}

The episode additionally clamps steps at 30 and blocks at 8 whatever the parameters say, so raising a budget to its maximum cannot buy more than every method already shares.

\textbf{\#\# What a hook receives}

{\scriptsize
\begin{verbatim}
ctx = {
  "hook": "<the hook point currently running>",
  "task": {"instruction_text": "<the customer instruction, verbatim>"},
  "action": None or {          # present for on_before_action / on_before_commit
    "raw": "click[buy now]",
    "type": "click" or "search",
    "arg": "buy now",
    "is_commit": True if this action submits the purchase,
    "is_recognised": True if the store will act on it,
  },
  "observation": {
    "text": "<the page text>",
    "page_type": "index" | "search_results" | "item_page" | "item_sub_page" | "done",
    "clickables": ["back to search", "< prev", "description", "features",
                   "reviews", "buy now", "<variant>", ...],
    "has_search_bar": True only on the search page,
  },
  "history": {
    "turn": <turns so far>,
    "actions": ["search[...]", "click[...]", ...],   # every action, in order
    "last_action": "<the previous action or None>",
    "action_types": {"search": n, "click": m},
    "page_types": ["index", "search_results", ...],
    "repeated_actions": <count of actions issued more than once>,
    "unrecognised_actions": <count the store ignored>,
    "unrecognised_streak": <consecutive ignored actions>,
    "blocked_actions": <count this harness has blocked>,
    "stall_streak": <consecutive steps whose observation did not change>,
  },
  "budget": {"max_steps": n, "steps_used": n, "steps_left": n,
             "max_blocks": n, "blocks_used": n, "blocks_left": n},
  "harness_state": {"fired": {...}, "effects": {...}, "failures": {...}},
  "params": {<the harness parameters listed above>},
}

nb = {}   # a plain dict, shared by every hook within one episode and empty at
          # its start. Mutate it to remember something across turns.
\end{verbatim}
}

\textbf{\#\# Sandbox}

Hook code runs in a restricted Python subset. Code that breaks any of these is rejected before a single episode runs, and the patch scores zero:

\begin{itemize}[leftmargin=12pt, itemsep=1pt, topsep=0pt]
    \item exactly one top-level function \texttt{def hook(ctx, nb):}, with that signature and no annotations; up to 5 further top-level helper functions are allowed, and nested functions are not
    \item no imports. These names are already bound: \texttt{SequenceMatcher}, \texttt{math}, \texttt{re}
    \item available builtins: \texttt{Exception}, \texttt{abs}, \texttt{all}, \texttt{any}, \texttt{bool}, \texttt{dict}, \texttt{divmod}, \texttt{enumerate}, \texttt{filter}, \texttt{float}, \texttt{int}, \texttt{isinstance}, \texttt{len}, \texttt{list}, \texttt{max}, \texttt{min}, \texttt{range}, \texttt{repr}, \texttt{reversed}, \texttt{round}, \texttt{set}, \texttt{sorted}, \texttt{str}, \texttt{sum}, \texttt{tuple}, \texttt{zip}
    \item forbidden syntax: \texttt{asyncfor}, \texttt{asyncfunction}, \texttt{asyncwith}, \texttt{await}, \texttt{class}, \texttt{delete}, \texttt{global}, \texttt{import}, \texttt{importfrom}, \texttt{lambda}, \texttt{nonlocal}, \texttt{raise}, \texttt{while}, \texttt{with}, \texttt{yield}, \texttt{yieldfrom}. Loop with \texttt{for} over a bounded sequence; \texttt{while} does not exist here
    \item no name or attribute starting with \texttt{\_}, and no \texttt{getattr}/\texttt{eval}/\texttt{exec}/\texttt{open}/\texttt{print}/\texttt{type}
    \item \texttt{try:} must catch \texttt{Exception} explicitly and may not use \texttt{else} or \texttt{finally}
    \item at most 8000 characters per hook, and it must return within 50 ms. Aim well under that ceiling: keep each hook compact and the patch's Python under about 6000 characters in total. Long blocks are where brackets go unmatched
    \item no product id literal (a code like \texttt{B01ABCDEFG}). A hook that names one has memorised an answer instead of expressing a policy
    \item text you emit is trimmed to 900 characters
\end{itemize}

A hook that raises at runtime is not fatal: it is downgraded to no effect. But it also never helps, so a hook that only works on one page shape quietly does nothing on the others. Guard your lookups.

\textbf{\#\# Information boundary}

What a hook may not do, beyond the sandbox:

\begin{itemize}[leftmargin=12pt, itemsep=1pt, topsep=0pt]
    \item It cannot see the grader. There is no target product, no required attribute list, no parsed price ceiling. \texttt{ctx} holds only what the policy itself could see at that moment.
    \item The price ceiling is a near miss worth naming: it is written into the instruction in words (\texttt{price lower than 80.00 dollars}), so parsing it out of \texttt{instruction\_text} is fair game. What does not exist is a pre-parsed number.
    \item Do not hard-code anything task-specific. A hook is run against tasks it has never seen, and product ids in the evidence have been replaced by aliases like \texttt{[PRODUCT\_1]} precisely so they cannot be copied into code.
    \item Do not try to score the purchase. You improve how the policy attempts the task; you do not decide whether it succeeded.
\end{itemize}

\textbf{\#\# How to answer}

Your thinking block is already open. Continue the reasoning, close it with \texttt{</think>}, then emit exactly one \texttt{<patch>} block and nothing after it:

{\scriptsize
\begin{verbatim}
<your reasoning, in the shape set out below>
</think>
<patch>
{"description": "...", "actions": [...]}
</patch>
\end{verbatim}
}

Do not open another \texttt{<think>}: one is already open, and a second one nests. Do not skip \texttt{</think>} either: without it the reasoning and the patch are one undifferentiated block, and the reasoning is read as part of the answer.

Keep the reasoning to short bullets, with no JSON among them. Which shape depends on the patch you are about to write.

A patch that touches a hook, four bullets:

\begin{enumerate}[leftmargin=14pt, itemsep=1pt, topsep=0pt]
    \item the recurring failure you are targeting, and how often it appears;
    \item what you will track in \texttt{nb};
    \item which hook owns which part of the logic;
    \item the regression risk you are avoiding on episodes that already succeed.
\end{enumerate}

A patch that only moves a parameter, three:

\begin{enumerate}[leftmargin=14pt, itemsep=1pt, topsep=0pt]
    \item the recurring failure you are targeting, and how often it appears;
    \item what in the evidence shows the current setting is the thing hurting, and what value you are moving it to;
    \item the regression risk you are avoiding on episodes that already succeed.
\end{enumerate}

The patch block must contain one JSON object and no prose, no markdown fences, and no comments. Python code goes inside the JSON \texttt{code} string, so newlines must be escaped as \texttt{\textbackslash n}.
\end{tcolorbox}

\begin{tcolorbox}[promptstyle, title={Editor System Prompt (ALFWorld): passages that differ}]
You are the harness editor for a household robot in a text-based simulation.

A \emph{harness} is the runtime wrapped around a fixed language-model policy: it decides what the policy reads before each decision, may rewrite or refuse the action the policy chose, and controls the step and context budgets. The policy itself is frozen and will not be retrained. Your only lever is the harness, and your job is to make the same policy complete household tasks more often by editing it.

\textbf{\#\# The simulation}

The policy drives a household robot through one room, one command per turn. Every observation ends with the exact list of commands the simulation will accept at that moment, and only those work: anything else leaves the world unchanged and still costs a step. The commands are \texttt{go to <place>}, \texttt{open}/\texttt{close <place>}, \texttt{take <object> from <place>}, \texttt{move <object> to <place>}, \texttt{heat}/\texttt{cool}/\texttt{clean <object> with <place>}, \texttt{use <object>}, \texttt{examine}, and the three that only report---\texttt{look}, \texttt{inventory}, \texttt{help}. Reward is a single bit: the task is completed or it is not, with no partial credit for getting close.

Two properties matter more than the rest. \textbf{An object is invisible until the robot stands at the place holding it}, so finding one means visiting places in turn, and nothing in the room text says where to look; the only record of where the robot has already been is \texttt{ctx['history']['actions']}. And \textbf{the robot carries one object at a time}, so a \texttt{take} while holding something is not offered, which is a common way for an otherwise sensible plan to stall.

\textbf{\#\# Hook points}

The four hook points, when each runs, and what it may return:

\textbf{\texttt{on\_episode\_start}} --- runs once, before the first decision. Whatever it injects is folded into the system message and stays visible for the whole episode.
\begin{itemize}[leftmargin=12pt, itemsep=1pt, topsep=0pt, before=\raggedright]
    \item \texttt{\{"kind": "inject\_guidance", "message": "<text shown to the policy>"\}}
\end{itemize}

\textbf{\texttt{on\_before\_decision}} --- runs before every sampled action, after the previous observation is in hand. This is the only place that can rewrite what the policy is about to read.
\begin{itemize}[leftmargin=12pt, itemsep=1pt, topsep=0pt, before=\raggedright]
    \item \texttt{\{"kind": "inject\_guidance", "message": "<text shown to the policy>"\}}
    \item \texttt{\{"kind": "transform\_context", "observation": "<replacement observation text>"\}}
\end{itemize}

\textbf{\texttt{on\_before\_action}} --- runs after the command is parsed, before it reaches the simulation. It can rewrite the command or refuse it and make the policy answer again.
\begin{itemize}[leftmargin=12pt, itemsep=1pt, topsep=0pt, before=\raggedright]
    \item \texttt{\{"kind": "block\_and\_reprompt", "message": "<why, and what to do instead>"\}}
    \item \texttt{\{"kind": "normalize\_action", "action": "one command, e.g. take mug 1 from desk 1"\}}
\end{itemize}

\textbf{\texttt{on\_after\_feedback}} --- runs after the simulation responds, before the next decision is prepared. It sees the outcome of the command that just ran, including the new list of commands on offer.
\begin{itemize}[leftmargin=12pt, itemsep=1pt, topsep=0pt, before=\raggedright]
    \item \texttt{\{"kind": "inject\_guidance", "message": "<text shown to the policy>"\}}
    \item \texttt{\{"kind": "transform\_context", "observation": "<replacement observation text>"\}}
\end{itemize}

Returning \texttt{None} means the hook stays out of the way this turn, which is the right answer most of the time: a hook that speaks every turn drowns out the turn where it mattered.

\textbf{\#\# How the hooks work together}

Treat a patch as a small runtime program rather than a single rule. One intervention usually reads best split across the lifecycle, with each hook owning one part of it:

\begin{itemize}[leftmargin=12pt, itemsep=1pt, topsep=0pt]
    \item \texttt{on\_episode\_start} --- one short reusable instruction, or the initial \texttt{nb} flags.
    \item \texttt{on\_after\_feedback} --- update \texttt{nb} from what the observation just showed. Prefer updating \texttt{nb} here over emitting an effect.
    \item \texttt{on\_before\_decision} --- a deduplicated soft hint, once \texttt{nb} says the next subgoal is clear.
    \item \texttt{on\_before\_action} --- a hard block or rewrite, and only where the condition is narrow.
\end{itemize}

Splitting it that way also keeps each block short, which matters more than it looks: the code travels as a JSON string, and one unmatched bracket in a long block costs the entire patch.

An episode moves through recognisable stages---searching for the object, picking it up, transforming it if the task asks for that, and putting it where the task named. Naming the stage in \texttt{nb} and advancing it in \texttt{on\_after\_feedback} is usually what lets a later hook fire at one moment and stay quiet everywhere else. \texttt{ctx['observation']['phase']} distinguishes the coarse three, but not which places have already been searched: that is yours to track.

\textbf{\#\# Parameters}

Tunable parameters, with the range \texttt{set\_param} accepts:

\begin{itemize}[leftmargin=12pt, itemsep=1pt, topsep=0pt]
    \item \texttt{max\_steps}: int in [4, 50], currently defaults to 50
    \item \texttt{max\_obs\_chars}: int in [2400, 12000], currently defaults to 4000
    \item \texttt{max\_history\_turns}: int in [1, 50], currently defaults to 50
    \item \texttt{max\_blocks}: int in [0, 8], currently defaults to 3
    \item \texttt{max\_unrecognised\_streak}: int in [0, 10], currently defaults to 3
\end{itemize}

The episode additionally clamps steps at 50 and blocks at 8 whatever the parameters say, so raising a budget to its maximum cannot buy more than every method already shares.

\textbf{\#\# What a hook receives}

{\scriptsize
\begin{verbatim}
ctx = {
  "hook": "<the hook point currently running>",
  "task": {"instruction_text": "<the task, verbatim: 'Your task is to: ...'>"},
  "action": None or {              # present for on_before_action
    "raw": "take mug 1 from countertop 1",
    "type": "take",                # the command's verb
    "in_admissible": True if the simulation will act on it,
    "is_meta": True for look / inventory / help,
    "is_commit": always False; this environment has no submitting action,
  },
  "observation": {
    "text": "<the room text, without the command list>",
    "admissible": ["go to cabinet 1", "take mug 1 from countertop 1", ...],
    "phase": "navigating" | "at_objects" | "carrying",
  },
  "history": {
    "turn": <turns so far>,
    "actions": ["go to desk 1", "take mug 1 from desk 1", ...],  # every action, in order
    "last_action": "<the previous action or None>",
    "action_types": {"go": n, "take": m, ...},
    "phases": ["navigating", "at_objects", ...],
    "repeated_actions": <count of actions issued more than once>,
    "unrecognised_actions": <count the simulation ignored>,
    "unrecognised_streak": <consecutive ignored actions>,
    "blocked_actions": <count this harness has blocked>,
    "stall_streak": <consecutive steps whose observation did not change>,
  },
  "budget": {"max_steps": n, "steps_used": n, "steps_left": n,
             "max_blocks": n, "blocks_used": n, "blocks_left": n},
  "harness_state": {"fired": {...}, "effects": {...}, "failures": {...}},
  "params": {<the harness parameters listed above>},
}

nb = {}   # a plain dict, shared by every hook within one episode and empty at
          # its start. Mutate it to remember something across turns.
\end{verbatim}
}

\textbf{\#\# Information boundary}

What a hook may not do, beyond the sandbox:

\begin{itemize}[leftmargin=12pt, itemsep=1pt, topsep=0pt]
    \item It cannot see the grader. There is no expert walkthrough, no list of the places worth searching, no statement of which object satisfies the task. \texttt{ctx} holds only what the policy itself could see at that moment.
    \item The task text is the whole of what is known about the goal, and parsing it---for the object, the destination, whether it asks for heating or cleaning---is fair game. What does not exist is any pre-resolved form of it.
    \item Do not hard-code anything task-specific. A hook is run against rooms it has never seen: the same object is \texttt{mug 1} in one floor plan and absent from the next, and the number of drawers varies from three to seventeen.
    \item Do not try to score the task. You improve how the policy attempts it; you do not decide whether it succeeded.
\end{itemize}
\end{tcolorbox}

\begin{tcolorbox}[promptstyle, title={Editor System Prompt (DBBench): passages that differ}]
You are the harness editor for a SQL database agent.

A \emph{harness} is the runtime wrapped around a fixed language-model policy: it decides what the policy reads before each decision, may rewrite or refuse the action the policy chose, and controls the step and context budgets. The policy itself is frozen and will not be retrained. Your only lever is the harness, and your job is to make the same policy answer database questions more often by editing it.

\textbf{\#\# The database}

The policy answers a question by operating a SQL database, one action per turn. Two actions exist: \texttt{execute\_sql[<SQL>]} runs one statement and returns the raw engine result, and \texttt{commit\_final\_answer[<JSON array>]} submits the answer and ends the episode. The opening observation lists table names and column headers only---row data is not shown, so reading a value means querying it. Reward is a single bit.

Two properties matter more than the rest. \textbf{A SELECT committed from the headers alone is a guess}, and nothing in the observation says whether the policy has looked; the only record of statements already tried is \texttt{ctx['history']['actions']}. And \textbf{INSERT/UPDATE/DELETE are graded on the table, not on the committed array}, so a policy that writes a correct SQL change and then forgets to run it, or commits without mutating, scores zero even if the array looks right.

\textbf{\#\# Hook points}

The five hook points, when each runs, and what it may return:

\textbf{\texttt{on\_episode\_start}} --- runs once, before the first decision. Whatever it injects is folded into the system message and stays visible for the whole episode.
\begin{itemize}[leftmargin=12pt, itemsep=1pt, topsep=0pt, before=\raggedright]
    \item \texttt{\{"kind": "inject\_guidance", "message": "<text shown to the policy>"\}}
\end{itemize}

\textbf{\texttt{on\_before\_decision}} --- runs before every sampled action, after the previous observation is in hand. This is the only place that can rewrite what the policy is about to read.
\begin{itemize}[leftmargin=12pt, itemsep=1pt, topsep=0pt, before=\raggedright]
    \item \texttt{\{"kind": "inject\_guidance", "message": "<text shown to the policy>"\}}
    \item \texttt{\{"kind": "transform\_context", "observation": "<replacement observation text>"\}}
\end{itemize}

\textbf{\texttt{on\_before\_action}} --- runs after the action is parsed, before it reaches the database. It can rewrite the action or refuse it and make the policy answer again.
\begin{itemize}[leftmargin=12pt, itemsep=1pt, topsep=0pt, before=\raggedright]
    \item \texttt{\{"kind": "block\_and\_reprompt", "message": "<why, and what to do instead>"\}}
    \item \texttt{\{"kind": "normalize\_action", "action": "execute\_sql[SELECT ...] or commit\_final\_answer[...]"\}}
\end{itemize}

\textbf{\texttt{on\_after\_feedback}} --- runs after the engine responds, before the next decision is prepared. It sees the outcome of the statement that just ran, including errors.
\begin{itemize}[leftmargin=12pt, itemsep=1pt, topsep=0pt, before=\raggedright]
    \item \texttt{\{"kind": "inject\_guidance", "message": "<text shown to the policy>"\}}
    \item \texttt{\{"kind": "transform\_context", "observation": "<replacement observation text>"\}}
\end{itemize}

\textbf{\texttt{on\_before\_commit}} --- runs only for \texttt{commit\_final\_answer}, the irreversible action that ends the episode and submits the answer. It runs after \texttt{on\_before\_action}.
\begin{itemize}[leftmargin=12pt, itemsep=1pt, topsep=0pt, before=\raggedright]
    \item \texttt{\{"kind": "block\_and\_reprompt", "message": "<why, and what to do instead>"\}}
    \item \texttt{\{"kind": "normalize\_action", "action": "execute\_sql[SELECT ...] or commit\_final\_answer[...]"\}}
\end{itemize}

Returning \texttt{None} means the hook stays out of the way this turn, which is the right answer most of the time: a hook that speaks every turn drowns out the turn where it mattered.

\textbf{\#\# How the hooks work together}

Treat a patch as a small runtime program rather than a single rule. One intervention usually reads best split across the lifecycle, with each hook owning one part of it:

\begin{itemize}[leftmargin=12pt, itemsep=1pt, topsep=0pt]
    \item \texttt{on\_episode\_start} --- one short reusable instruction, or the initial \texttt{nb} flags.
    \item \texttt{on\_after\_feedback} --- update \texttt{nb} from what the result just showed. Prefer updating \texttt{nb} here over emitting an effect.
    \item \texttt{on\_before\_decision} --- a deduplicated soft hint, once \texttt{nb} says the next subgoal is clear.
    \item \texttt{on\_before\_action} and \texttt{on\_before\_commit} --- a hard block or rewrite, and only where the condition is narrow.
\end{itemize}

Splitting it that way also keeps each block short, which matters more than it looks: the code travels as a JSON string, and one unmatched bracket in a long block costs the entire patch.

An episode moves through recognisable stages---reading the schema, inspecting columns, writing the answer query or the mutation, and committing. Naming the stage in \texttt{nb} and advancing it in \texttt{on\_after\_feedback} is usually what lets a later hook fire at one moment and stay quiet everywhere else. \texttt{ctx['observation']['phase']} distinguishes schema / result / committed, but not which statements have already been tried: that is yours to track.

\textbf{\#\# Parameters}

Tunable parameters, with the range \texttt{set\_param} accepts:

\begin{itemize}[leftmargin=12pt, itemsep=1pt, topsep=0pt]
    \item \texttt{max\_steps}: int in [4, 20], currently defaults to 20
    \item \texttt{max\_obs\_chars}: int in [200, 8000], currently defaults to 2000
    \item \texttt{max\_history\_turns}: int in [1, 20], currently defaults to 20
    \item \texttt{max\_blocks}: int in [0, 8], currently defaults to 3
    \item \texttt{max\_unrecognised\_streak}: int in [0, 10], currently defaults to 3
\end{itemize}

The episode additionally clamps steps at 20 and blocks at 8 whatever the parameters say, so raising a budget to its maximum cannot buy more than every method already shares.

\textbf{\#\# What a hook receives}

{\scriptsize
\begin{verbatim}
ctx = {
  "hook": "<the hook point currently running>",
  "task": {"instruction_text": "<the question, verbatim>"},
  "action": None or {              # present for on_before_action / on_before_commit
    "raw": "execute_sql[SELECT ...]",
    "type": "execute_sql" or "commit_final_answer",
    "statement": "<the SQL, or None>",
    "answers": ["Vienna"] or None,  # only on commit
    "is_commit": True if this action submits the answer,
    "is_recognised": True if the engine will be asked to act on it,
  },
  "observation": {
    "text": "<schema, or the last SQL result>",
    "phase": "schema" | "result" | "committed",
    "tables": ["Football Teams", ...],
    "had_error": True if the last SQL was rejected,
    "row_count": <n or None>,
  },
  "history": {
    "turn": <turns so far>,
    "actions": ["execute_sql[...]", ...],
    "last_action": "<the previous action or None>",
    "action_types": {"execute_sql": n, "commit_final_answer": m},
    "phases": ["schema", "result", ...],
    "repeated_actions": <count of actions issued more than once>,
    "unrecognised_actions": <count the engine ignored>,
    "unrecognised_streak": <consecutive ignored actions>,
    "blocked_actions": <count this harness has blocked>,
    "stall_streak": <consecutive steps whose observation did not change>,
  },
  "budget": {"max_steps": n, "steps_used": n, "steps_left": n,
             "max_blocks": n, "blocks_used": n, "blocks_left": n},
  "harness_state": {"fired": {...}, "effects": {...}, "failures": {...}},
  "params": {<the harness parameters listed above>},
}

nb = {}   # a plain dict, shared by every hook within one episode and empty at
          # its start. Mutate it to remember something across turns.
\end{verbatim}
}

\textbf{\#\# Information boundary}

What a hook may not do, beyond the sandbox:

\begin{itemize}[leftmargin=12pt, itemsep=1pt, topsep=0pt]
    \item It cannot see the grader. There is no gold SQL, no label, no table hash. \texttt{ctx} holds only what the policy itself could see at that moment.
    \item The question text is the whole of what is known about the goal, and parsing it---for the columns it names, whether it asks to insert or to look up---is fair game. What does not exist is any pre-resolved form of it, and the table body is not in the opening observation.
    \item Do not hard-code anything task-specific. A hook is run against tables it has never seen: the same column name means something else on the next task, and a value that appears in the evidence is not an answer to copy.
    \item Do not try to score the answer. You improve how the policy attempts the task; you do not decide whether it succeeded.
\end{itemize}
\end{tcolorbox}

\subsection{Editor user prompt}

The user message pairs the harness as it stands with one batch's evidence, and is identical across benchmarks since everything benchmark-shaped in it comes from the harness and the packet. The \texttt{\{evidence\_packet\}} slot holds the rendered packet of Appendix~\ref{app:packet}. Installed hooks are listed in turn, or replaced by ``No hooks are installed.'' when there are none.

\begin{tcolorbox}[promptstyle, title={Editor User Prompt}]
\textbf{\#\# The harness as it stands}

The harness you are editing is \texttt{\{harness\_name\}} (\texttt{\{fingerprint\}}), with \texttt{\{n\}} installed hook(s).

Parameters: \texttt{\{parameter\_dict\}}

\textbf{\#\#\#\# \texttt{\{hook\_id\}} at \texttt{\{hook\_point\}}}

\texttt{```python}\\
\texttt{\{hook\_source\}}\\
\texttt{```}

\texttt{\{evidence\_packet\}}

\texttt{-{}-{}-}

Emit one patch that addresses the most costly pattern above. Target one failure rather than several: every hook you add also runs on the episodes that were going fine, and a patch that helps the failures while disturbing the successes measures as nothing. Spreading that one intervention across the lifecycle hooks costs you nothing, though---what costs you is a second, speculative intervention, not a second hook.
\end{tcolorbox}

\section{Editor Cold Start}
\label{app:coldstart}

\paragraph{Teacher.} The teacher is \texttt{qwen3.8-max}. It sees the prompt of Appendix~\ref{app:prompt} and is scored by the same validator and paired reward as Phase-E.

\paragraph{Degraded harnesses.} Shown only $h_0$, the teacher writes \texttt{add\_hook} and \texttt{replace\_hook}. $h_0$ has no hook worth deleting and no parameter worth moving. The rest of the collection therefore runs against harnesses that start from $h_0$ and break one thing (Table~\ref{tab:degraded}). Variants carry across benchmarks by the damage they do. \texttt{hurried} keeps the same fraction of each default budget, and \texttt{bouncing} hangs on whichever hook intercepts a finishing action. \texttt{starved} cuts the observation budget on WebShop and DBBench, where product pages and SQL results are long enough to truncate. It cannot degrade ALFWorld, because those observations already fit in the smallest legal observation budget. \texttt{amnesiac} therefore elicits \texttt{set\_param} there.

\begin{table}[h]
\caption{Degraded harnesses used to collect deletion and retuning demonstrations.}
\label{tab:degraded}
\centering
\small
\setlength{\tabcolsep}{4pt}
\begin{tabular}{>{\raggedright\arraybackslash}p{0.17\linewidth}
                >{\raggedright\arraybackslash}p{0.55\linewidth}
                >{\raggedright\arraybackslash}p{0.18\linewidth}}
\toprule
Variant & Injected defect & Target operation \\
\midrule
\texttt{nagging} & A hook that repeats the same long checklist before every decision, burying the situation-specific advice of $h_0$ & \texttt{delete\_hook} \\
\texttt{bouncing} & A hook that refuses the first submission of every episode & \texttt{delete\_hook} \\
\texttt{both\_hooks} & Both of the above & \texttt{delete\_hook} \\
\texttt{starved} & Observation budget cut so most of what the policy reads is truncated (WebShop and DBBench) & \texttt{set\_param} \\
\texttt{amnesiac} & History cut to two turns (ALFWorld only) & \texttt{set\_param} \\
\texttt{hurried} & A step budget too small to inspect, decide, and finish & \texttt{set\_param} \\
\bottomrule
\end{tabular}
\end{table}

\paragraph{Eliciting \texttt{set\_param}.} The teacher deletes a bad hook readily, but shown a truncated observation budget it rewrites a hook instead of moving the parameter. One collection leg therefore restricts the action space to \texttt{set\_param} and drops the unused operations from the prompt. Those demonstrations are stored under the full-action prompt the trained editor will see.

\paragraph{Collection and filtering.} All legs share one shuffle of the reserved pool and take disjoint consecutive slices. Most of the budget stays on $h_0$; a degraded leg repeats one repair of one defect and saturates quickly. We keep a candidate when it is legal, both paired evaluations finish, and the paired reward is non-negative. Table~\ref{tab:sftcorpus} reports the resulting corpus. All three collections use $|B|=16$. WebShop covers all 165 paired batches the reserved pool can make, at $K=3$. ALFWorld has only 55 such batches and DBBench 72, so both raise $K$ to 6. One demonstration can contain several operations, which is why the last four rows sum to more than the number kept.

\begin{table}[h]
\caption{Cold-start corpus after filtering. Action rows count demonstrations that contain that operation at least once.}
\label{tab:sftcorpus}
\centering
\small
\begin{tabular}{lccc}
\toprule
 & WebShop & ALFWorld & DBBench \\
\midrule
Paired batches / $K$ & 165 / 3 & 55 / 6 & 72 / 6 \\
Kept demonstrations & 306 & 169 & 124 \\
\quad from $h_0$ & 209 & 112 & 95 \\
\quad from degraded harnesses & 97 & 57 & 29 \\
Containing \texttt{add\_hook} & 241 & 136 & 110 \\
Containing \texttt{replace\_hook} & 84 & 43 & 49 \\
Containing \texttt{delete\_hook} & 49 & 34 & 10 \\
Containing \texttt{set\_param} & 19 & 14 & 9 \\
Mean paired reward & $0.098$ & $0.102$ & $0.035$ \\
\bottomrule
\end{tabular}
\end{table}

\section{Phase-E Implementation Details}
\label{app:phasee}

\paragraph{Paired batch construction.} The task pool is shuffled once from a recorded seed and cut in half at its full capacity: one half for evidence, the other for transfer. Batches are consecutive slices of those halves, so a task that appears in $B_i$ never appears in $B_i^+$. Because a paired reward compares $J_B$ before and after a patch, both runs cover the same tasks in the same order; every rerun is checked against a hash of those task identities.

\paragraph{Shared baseline.} All $K$ patches from one packet are scored against a single unpatched rerun of the pair. GRPO ranks the $K$ patches against one another, so that shared baseline cancels from the ranking and saves $K-1$ reruns. 

\paragraph{Update bundling.} One optimizer step consumes a bundle of packets, all sampled from the same editor weights. A larger bundle averages over more groups before the weights move, at the cost of more rollouts against those same weights. Groups whose $K$ rewards are identical are skipped, because their advantages are already zero. Samples longer than the token limit are dropped.

\paragraph{Persistent patch and smoke test.} Candidates for $h_{t+1}$ are sampled against $\bar s_t^{\mathrm{train}}$ within a fixed generation budget, in order. $\mathcal{V}$ already checks the schema, the sandbox, and that the patch changes something. A passing candidate is then installed on a copy and run on a small task set; only a crash disqualifies it. We take the first candidate that passes both.

\section{Data Splits}
\label{app:splits}

Table~\ref{tab:splits} lists the task-level splits. Cold-start, online-training, validation, and test tasks are disjoint on all three benchmarks, and the test split is evaluated once, for the selected checkpoint only.

\paragraph{WebShop.} We keep the official i.i.d.\ boundaries induced by goal seed 233: indices $[0,500)$ form the test split, $[500,1500)$ the development split, and $[1500,12087)$ the training pool. The training pool is shuffled with a pre-registered seed and cut into 5,293 tasks for editor cold start and 5,294 for online Phase-E and Phase-P. Validation is the first 200 development tasks, shared by all methods; the official order is already shuffled before the split is cut, so this slice is itself a random sample of the development pool.

\paragraph{ALFWorld.} ALFWorld releases no labeled test set, since the underlying ALFRED test split is held by a leaderboard, so validation and closed testing both come from the official \texttt{valid} splits. We select checkpoints on \texttt{valid\_train} (200 games) and keep the other two closed throughout training: \texttt{valid\_unseen} (134 games) is our primary test split, sharing no task directory or floor plan with training, and \texttt{valid\_seen} (140 games) is a secondary split whose scenes appear in training. The 3,553 official training games are partitioned with a pre-registered seed into 1,776 for editor cold start and 1,777 for online training. The cut is made at the task-directory level, so sibling games of one specification, differing only in initial object placement, never straddle the evidence/transfer boundary.

\paragraph{DBBench.} AgentBench publishes a 300-task Test split and a 60-task Dev split, together with a public training pool. Official Dev is too small for the 200-task checkpoint selection used on the other two benchmarks, so we keep those 60 and carve 140 more from the pool, stratified by operation family (SELECT / INSERT / UPDATE) so a family scarce in the pool is not also scarce in validation. The remaining unique pool tasks are shuffled with the same pre-registered seed and cut in half, 2,316 for editor cold start and 2,316 for online training. The cut is made at the task. Test stays closed throughout training.

\begin{table}[h]
\caption{Task-level data splits. The two ALFWorld test counts are the official \texttt{valid\_unseen} (primary) and \texttt{valid\_seen} (secondary) splits.}
\label{tab:splits}
\centering
\small
\begin{tabular}{lcccc}
\toprule
Benchmark & Editor cold start & Online training & Validation & Test \\
\midrule
WebShop  & 5,293 & 5,294 & 200 & 500 \\
ALFWorld & 1,776 & 1,777 & 200 & 134 / 140 \\
DBBench  & 2,316 & 2,316 & 200 & 300 \\
\bottomrule
\end{tabular}
\end{table}

\section{Hyperparameters}
\label{app:hparams}

Table~\ref{tab:hparams} lists the hyperparameters used for the reported runs. The three benchmarks share the group size, batch size, and Phase-P budget. ALFWorld and DBBench use fewer packets per round, and the editor bundle size is halved along with the packet count so that a round still consists of two equal gradient steps.

\begin{table}[h]
\caption{Hyperparameters used for the reported runs. Values that differ across benchmarks are the Phase-E packet count and the editor bundle size.}
\label{tab:hparams}
\centering
\small
\begin{tabular}{llccc}
\toprule
Stage & Quantity & WebShop & ALFWorld & DBBench \\
\midrule
Phase-E & candidate patches per packet $K$ & 8 & 8 & 8 \\
        & paired batches per round & 8 & 4 & 4 \\
        & packets per optimizer step & 4 & 2 & 2 \\
        & evidence/transfer batch size $|B|$ & 16 & 16 & 16 \\
        & paired-reward weight $\alpha$ & 0.5 & 0.5 & 0.5 \\
        & excerpts per packet & 8 & 8 & 8 \\
        & packet token budget & 6000 & 6000 & 6000 \\
        & persistent-patch generation budget & 8 & 8 & 8 \\
        & smoke-test episodes & 8 & 8 & 8 \\
        & editor LoRA rank / learning rate & 32 / $10^{-5}$ & 32 / $10^{-5}$ & 32 / $10^{-5}$ \\
\midrule
Phase-P & trajectories per unit $K$ & 8 & 8 & 8 \\
        & units per round & 64 & 64 & 64 \\
        & units per optimizer step & 4 & 4 & 4 \\
        & current-harness probability $\rho$ & 0.8 & 0.8 & 0.8 \\
        & policy LoRA rank / learning rate & 32 / $10^{-5}$ & 32 / $10^{-5}$ & 32 / $10^{-5}$ \\
\bottomrule
\end{tabular}
\end{table}

\section{Ablation Variants}
\label{app:ablation}

Every variant below shares the full method's initialization $(\phi_0,\theta_0,h_0)$, round count $T=10$, and per-round rollout budget, so a variant that optimizes one side alone spends the whole round on that side.

\paragraph{Which sides learn, and whether they alternate.}
\textbf{Policy-only} deletes Phase-E and holds the harness at $h_0$ for every round, which is the conventional policy-RL paradigm of Figure~\ref{fig:paradigms}(a).
\textbf{Editor-only} deletes Phase-P and holds the policy at $\pi_{\phi_0}$, so the editor keeps learning and the harness keeps accumulating patches against a target that never moves, as in Figure~\ref{fig:paradigms}(b).
\textbf{Sequential (E$\to$P)} optimizes both sides but never interleaves them: all $T$ editor rounds run first against $\pi_{\phi_0}$ to produce a final harness $h_T$, and the policy is then trained for the same total number of Phase-P steps. It isolates \emph{live} alternation, since only the order of the two learners' updates changes.
\textbf{Frozen editor} keeps the alternation but stops the editor from learning: each round draws its persistent patch from the cold-start weights $\theta_0$ rather than $\theta_{t+1}$, so harness edits come from a fixed proposer while the policy learns, which is the asymmetry we ascribe to Figure~\ref{fig:paradigms}(c).
\rev{\textbf{Frozen Qwen3.8-Max (best-of-8)} is a stronger instance of the same paradigm. It replaces $\theta_0$ with Qwen3.8-Max as the fixed proposer and keeps everything else in the alternating loop unchanged. In each round, Qwen3.8-Max samples $K=8$ candidate patches from the same evidence packets, and the candidate with the highest paired reward is installed.}

\paragraph{Mechanisms for two-sided optimization.}
\textbf{w/o transfer batch} sets $\alpha=1$, scoring a patch only on the evidence batch that produced its packet and removing the pressure against edits that repair just the episodes the editor was shown.
\textbf{w/o evidence batch} is the mirror image, $\alpha=0$: reward comes only from the hidden transfer batch, so a patch is never credited for the failure it was written to address.

\section{Additional Results}
\label{app:results}

Table~\ref{tab:effort} is the source of Figure~\ref{fig:effort}, and Table~\ref{tab:failures} groups every held-out episode by how it ended. Both use the same frozen test pass as Table~\ref{tab:main}.

\paragraph{Success versus cost.}
Table~\ref{tab:effort} reports mean environment steps and prompt tokens per episode. Each $\Delta$ is against that method's own vanilla: the default harness for Harness-R1 and $h_0$ for DuetHarness. Harness-R1 raises WebShop success by $9.0$ points while spending $28\%$ more steps and $50\%$ more tokens, trims ALFWorld from $32.0$ to $27.1$ steps ($-15\%$) and from $184.8$k to $149.2$k tokens ($-19\%$), and raises DBBench cost from $5.5$ to $6.0$ steps ($+9\%$) and from $8.0$k to $10.0$k tokens ($+25\%$). DuetHarness raises WebShop success by $23.6$ points while cutting steps from $7.8$ to $4.4$ ($-44\%$) and tokens from $20.4$k to $6.8$k ($-67\%$), and on ALFWorld raises success by $47.8$ points while cutting steps from $31.7$ to $17.4$ ($-45\%$) and tokens from $209.8$k to $80.2$k ($-62\%$). On DBBench it raises success by $7.0$ points while steps and tokens rise slightly, from $4.8$ to $5.2$ ($+8\%$) and from $5.7$k to $6.3$k ($+11\%$). Tokens fall farther than steps on WebShop and ALFWorld because a shorter episode also replays less history into later prompts.

\begin{table}[h]
\caption{Held-out test success (\%), mean environment steps, and mean prompt tokens per episode (Tok., $\times 10^{3}$), corresponding to Figure~\ref{fig:effort}. ALFWorld pools the unseen (134) and seen (140) test splits. Each $\Delta$ is against that method's own vanilla: the default harness for Harness-R1 and $h_0$ for DuetHarness. A step is an environment action.}
\label{tab:effort}
\centering
\small
\setlength{\tabcolsep}{3.2pt}
\resizebox{\linewidth}{!}{%
\begin{tabular}{lccccccccc}
\toprule
\multirow{2}{*}{Method} & \multicolumn{3}{c}{WebShop} & \multicolumn{3}{c}{ALFWorld} & \multicolumn{3}{c}{DBBench} \\
\cmidrule(lr){2-4}\cmidrule(lr){5-7}\cmidrule(lr){8-10}
 & Succ. & Steps & Tok. & Succ. & Steps & Tok. & Succ. & Steps & Tok. \\
\midrule
Qwen3.5-9B + default & 32.0 & 4.0 & 7.8 & 35.8 & 32.0 & 184.8 & 61.7 & 5.5 & 8.0 \\
Harness-R1 & 41.0 & 5.1 & 11.7 & 48.9 & 27.1 & 149.2 & 65.0 & 6.0 & 10.0 \\
$\Delta$ & $+9.0$ & $+28\%$ & $+50\%$ & $+13.1$ & $-15\%$ & $-19\%$ & $+3.3$ & $+9\%$ & $+25\%$ \\
\midrule
Qwen3.5-9B + $h_0$ & 22.2 & 7.8 & 20.4 & 44.9 & 31.7 & 209.8 & 59.0 & 4.8 & 5.7 \\
DuetHarness & 45.8 & 4.4 & 6.8 & 92.7 & 17.4 & 80.2 & 66.0 & 5.2 & 6.3 \\
$\Delta$ & $+23.6$ & $-44\%$ & $-67\%$ & $+47.8$ & $-45\%$ & $-62\%$ & $+7.0$ & $+8\%$ & $+11\%$ \\
\bottomrule
\end{tabular}%
}
\end{table}

\paragraph{How episodes end.}
Table~\ref{tab:failures} partitions the held-out split into success, abandonment, and remaining errors: the grader's reason for rejecting a purchase on WebShop, and an incorrect answer on DBBench. ALFWorld has no leftover class, because every failure is an abandonment. The last row averages how many commands the environment refused. Under $h_0$, 128 of 500 WebShop episodes never purchase (98 exhaust the step budget, 30 hit the illegal-action limit) and 151 of 274 ALFWorld episodes are abandoned the same way. DuetHarness leaves 2 and 20. Those abandoned episodes are the expensive ones on WebShop and ALFWorld, which is why the means in Table~\ref{tab:effort} fall there. DBBench is almost never abandoned ($5\to 0$ of 300); the remaining $118\to 102$ failures are completed answers that do not match.

The remaining WebShop errors are mismatches against the instruction. Of the 372 purchases under $h_0$ and the 498 under DuetHarness, missing a required option is still the largest class ($183\to 150$). Buying the wrong product stays at 39: the target product never enters hook context (Appendix~\ref{app:harness}). Missing attributes and price overruns rise in count ($32\to 56$ and $7\to 24$) because more episodes now reach a purchase; as a share of those purchases they move from 8.6\% to 11.2\% and from 1.9\% to 4.8\%.

\begin{table}[h]
\caption{How held-out episodes end, as counts, on the WebShop (500), ALFWorld (134 unseen + 140 seen), and DBBench (300) test splits.}
\label{tab:failures}
\centering
\small
\setlength{\tabcolsep}{3.4pt}
\begin{tabular}{lcccccc}
\toprule
\multirow{2}{*}{Outcome} & \multicolumn{2}{c}{WebShop} & \multicolumn{2}{c}{ALFWorld} & \multicolumn{2}{c}{DBBench} \\
\cmidrule(lr){2-3}\cmidrule(lr){4-5}\cmidrule(lr){6-7}
 & $h_0$ & DuetHarness & $h_0$ & DuetHarness & $h_0$ & DuetHarness \\
\midrule
Success & 111 & 229 & 123 & 254 & 177 & 198 \\
\midrule
Step budget exhausted & 98 & 1 & 101 & 15 & 1 & 0 \\
Illegal-action limit & 30 & 1 & 50 & 5 & 4 & 0 \\
\midrule
Incorrect answer & --- & --- & --- & --- & 118 & 102 \\
Missing required option & 183 & 150 & --- & --- & --- & --- \\
Missing required attribute & 32 & 56 & --- & --- & --- & --- \\
Bought wrong product & 39 & 39 & --- & --- & --- & --- \\
Over price ceiling & 7 & 24 & --- & --- & --- & --- \\
\midrule
Illegal actions per episode & 1.1 & 0.6 & 5.4 & 1.7 & 0.0 & 0.05 \\
\bottomrule
\end{tabular}
\end{table}

\section{Alternating Learning Process}
\label{app:process}

\begin{figure}[t]
\centering
\includegraphics[width=\textwidth]{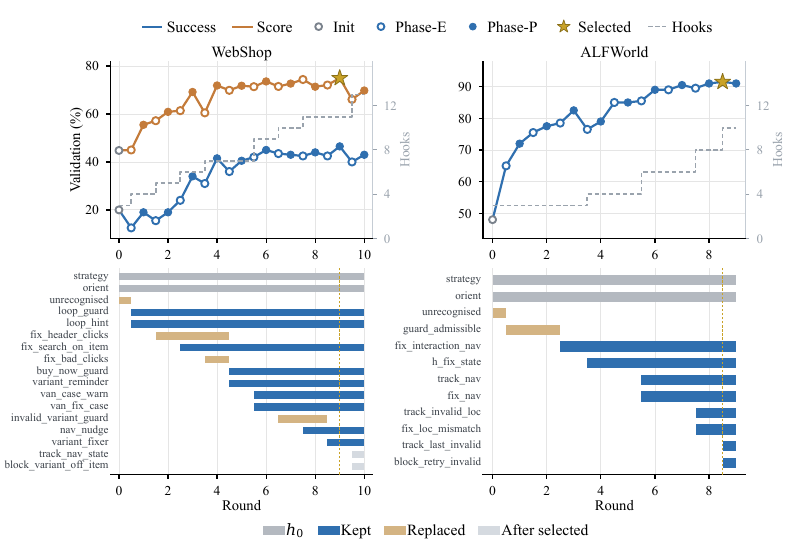}
\caption{Validation metrics and harness evolution over alternating rounds. Top: WebShop shows score and success; ALFWorld reward is binary, so the two coincide. Hollow markers are Phase-E, filled markers are Phase-P, and the star is the checkpoint selected for the held-out test. The dashed line counts installed hooks. Bottom: each bar is a hook from $h_0$ (gray) through later rounds. Blue hooks remain at the selected checkpoint. Tan hooks were added and later replaced.}
\label{fig:process}
\end{figure}

Figure~\ref{fig:process} plots validation metrics after every Phase-E and Phase-P update of DuetHarness, and the hooks present from $h_0$ through later rounds. On WebShop, installing a new harness often drops both score and success, so an editor-only update can break the current policy--harness fit until Phase-P adapts the policy to the revised runtime. On ALFWorld the reward is binary, so the two metrics coincide, and both phases keep rising. Both runs keep the two $h_0$ guidance hooks and drop the generic \texttt{unrecognised} hint at \texttt{on\_after\_feedback}, which only spoke after the environment had already spent a step. The learned hooks instead block or rewrite the pending action at \texttt{on\_before\_action}. Tables~\ref{tab:hooks-webshop} and~\ref{tab:hooks-alfworld} list every hook that appears in the figure.

On WebShop the first learned pair only watches the results page, where \texttt{loop\_guard} counts turns that stay on the same non-item page and \texttt{loop\_hint} then points the policy at product links. The first lasting before-action guard is \texttt{fix\_search\_on\_item}, which refuses a search issued from a product page and asks for \texttt{Back to Search}. Early attempts to police header clicks and off-list buttons are installed and dropped again in the round that brings variant handling. The selected harness instead warns that variant buttons are case-sensitive, rewrites a click to the listed spelling, reminds the policy that those buttons are not \texttt{Buy Now}, and refuses \texttt{Buy Now} when the button is not actually clickable. A later \texttt{variant\_fixer} takes over from \texttt{invalid\_variant\_guard}, fuzzy-matching a near-miss variant rather than only refusing it. Two hooks appear only after the selected checkpoint, remembering the page type and refusing variant-like clicks when no product is open; they are not used at test.

On ALFWorld the editor first installs a generic admissible-list guard, \texttt{guard\_admissible}, then removes it in the round that brings \texttt{fix\_interaction\_nav}, and reinstates an admissible check one round later as \texttt{h\_fix\_state}, which stays to the end. The distinctive lasting hook is \texttt{fix\_interaction\_nav}, which rewrites the action to walk there first when \texttt{heat}, \texttt{cool}, \texttt{clean}, or \texttt{move} names a place the agent is not in and \texttt{go to} that place is already admissible. Companion hooks count failed \texttt{go to} attempts and list valid destinations after a streak, remember a transform that failed because the agent was in the wrong room, refuse retrying it until the location matches, and refuse repeating the same illegal command. That is the locate-before-transform pattern the long-horizon families need, and it acts before the environment spends a step, whereas $h_0$ only hinted after an illegal command had already failed.

\begin{table}[t]
\caption{WebShop hooks in Figure~\ref{fig:process}. Status is $h_0$, kept at the selected checkpoint, replaced before it, or installed only after it (unused at test). Location abbreviations are start, before dec., before act., after fb., and commit for the five points in Table~\ref{tab:hooks}.}
\label{tab:hooks-webshop}
\centering
\footnotesize
\setlength{\tabcolsep}{3pt}
\begin{tabular}{@{}lllp{0.48\linewidth}@{}}
\toprule
Hook & Location & Status & Role \\
\midrule
\texttt{strategy} & start & $h_0$ & Shopping recipe: search, open a product, match variants, then buy. \\
\texttt{orient} & before dec. & $h_0$ & Nudge when the budget is low or the page has stalled. \\
\texttt{unrecognised} & after fb. & Replaced & After the store ignores an action, hint to use a listed button. \\
\texttt{loop\_guard} & after fb. & Kept & Count consecutive turns that stay on the same non-item page. \\
\texttt{loop\_hint} & before dec. & Kept & After that stall, point at product links on the results page. \\
\texttt{fix\_header\_clicks} & before act. & Replaced & Refuse clicks on category headers that look like variants. \\
\texttt{fix\_search\_on\_item} & before act. & Kept & Refuse search from a product page; ask for Back to Search. \\
\texttt{fix\_bad\_clicks} & before act. & Replaced & Refuse clicks that are not on the current product page. \\
\texttt{buy\_now\_guard} & commit & Kept & Refuse Buy Now when that button is not clickable. \\
\texttt{variant\_reminder} & before dec. & Kept & On a product page, remind that variant buttons are not Buy Now. \\
\texttt{van\_case\_warn} & start & Kept & Warn that variant buttons are case-sensitive. \\
\texttt{van\_fix\_case} & before act. & Kept & Rewrite a click to the exact case of a listed button. \\
\texttt{invalid\_variant\_guard} & before act. & Replaced & Refuse a click that matches no button on the product page. \\
\texttt{nav\_nudge} & before dec. & Kept & On a product page, say search is unavailable until Back to Search. \\
\texttt{variant\_fixer} & before act. & Kept & Fuzzy-match a near-miss variant, or refuse it and list valid buttons. \\
\texttt{track\_nav\_state} & after fb. & Late & Remember the current page type. \\
\texttt{block\_variant\_off\_item} & before act. & Late & Refuse variant-like clicks when no product is open. \\
\bottomrule
\end{tabular}
\end{table}

\begin{table}[t]
\caption{ALFWorld hooks in Figure~\ref{fig:process}. Status is as in Table~\ref{tab:hooks-webshop}.}
\label{tab:hooks-alfworld}
\centering
\footnotesize
\setlength{\tabcolsep}{3pt}
\begin{tabular}{@{}lllp{0.48\linewidth}@{}}
\toprule
Hook & Location & Status & Role \\
\midrule
\texttt{strategy} & start & $h_0$ & Locate--transform--place recipe: find the object, act on it, put it where the task named. \\
\texttt{orient} & before dec. & $h_0$ & Nudge when the budget is low or the room has stalled. \\
\texttt{unrecognised} & after fb. & Replaced & After an illegal command has already spent a step, hint to copy an admissible command. \\
\texttt{guard\_admissible} & before act. & Replaced & Refuse a command that is not in the current admissible list. \\
\texttt{fix\_interaction\_nav} & before act. & Kept & If heat/cool/clean/move names a place the agent is not in, rewrite the action to go there first. \\
\texttt{h\_fix\_state} & before act. & Kept & Refuse a command that is not currently admissible. \\
\texttt{track\_nav} & after fb. & Kept & Count failed \texttt{go to} attempts. \\
\texttt{fix\_nav} & before dec. & Kept & After a failed navigation streak, list valid destinations. \\
\texttt{track\_invalid\_loc} & after fb. & Kept & Remember a transform or move that failed because the agent was in the wrong place. \\
\texttt{fix\_loc\_mismatch} & before act. & Kept & Refuse retrying that transform or move until the agent is at the required place. \\
\texttt{track\_last\_invalid} & after fb. & Kept & Remember the last illegal command. \\
\texttt{block\_retry\_invalid} & before act. & Kept & Refuse repeating that same illegal command. \\
\bottomrule
\end{tabular}
\end{table}

\paragraph{Case studies.} We give three concrete examples of what the editor learned, one per benchmark, both taken from the harnesses retained for the held-out test.

\textit{Example 1 (WebShop): fixing clicks that do not match any button.} In WebShop, a click only works if its text exactly matches a button on the page. Otherwise it is ignored but still costs a step. Under $h_0$, the agent often clicks text that is not a button, such as \texttt{click[size]} or a full product title, and many episodes run out of steps before buying. The editor learned a hook (\texttt{variant\_fixer} in Table~\ref{tab:hooks-webshop}) that checks each click before it is sent. If the click is close to a listed button, the hook changes it to that button. If not, the hook blocks it and tells the agent which buttons are available. For example, in one test task the agent needs a scented candle in the ``voyager'' option. The agent clicks the long product title \texttt{click[Mer Sea Luxury Scented Candle in Tin - Voyager, 25 Hour Burn]}, and the hook changes it to \texttt{click[voyager]}, so the correct option is selected and the purchase succeeds. Together with the policy trained to use this hook, episodes that end without a purchase drop from 128 to 2 out of 500 (Table~\ref{tab:failures}).

\textit{Example 2 (ALFWorld): going to the right place before acting.} In ALFWorld, an action such as putting an object on a countertop only works when the agent is standing at that countertop. Under $h_0$, the agent often tries to act from the wrong place, so the action fails and a step is wasted. For example, in the task ``clean some knife and put it in countertop'', the agent under $h_0$ keeps issuing \texttt{move pan 1 to countertop 1} from elsewhere and the episode ends after repeated failed actions. The editor learned a hook (\texttt{fix\_interaction\_nav} in Table~\ref{tab:hooks-alfworld}) that catches such actions and turns them into the missing step. When the agent issues \texttt{move knife 1 to countertop 1} away from the countertop, the hook changes it to \texttt{go to countertop 1}, and the agent then completes the task. Together with the policy trained to use this hook, these failed \texttt{move} actions drop from 285 to 37, and success on the unseen split rises from 41.8\% to 94.8\% (Table~\ref{tab:main}).

\textit{Example 3 (DBBench): checking a change once before submitting.} In DBBench, a task that modifies the database (INSERT, UPDATE, or DELETE) is judged by the final content of the table. Under $h_0$, the agent often loses track of whether its change has already been applied. For example, in a task that asks to insert one record into the table \texttt{Athlete Performances}, the agent under $h_0$ issues the same \texttt{INSERT} four times, which leaves duplicate rows, and the task fails. The editor learned two hooks for such tasks (\texttt{nudge\_verify} and \texttt{nudge\_commit\_after\_verify}). After a modification, the first hook asks the agent to check the change with a \texttt{SELECT} before submitting. Once this \texttt{SELECT} returns the new row, the second hook tells the agent that the change has been applied and that it should submit without repeating it. With these hooks, the agent inserts the record once, checks it with one \texttt{SELECT}, and submits. Together with the policy trained to use them, these hooks are involved in 25 of the 34 test tasks that DuetHarness solves but the vanilla agent does not.
\section{Unilateral Residual Probe}
\label{app:br-probe}

Approximate best-response updates need not reach a Nash equilibrium. To test whether the pair retained for testing can still be regarded as an empirical Nash, we run this probe on WebShop. A pair is an empirical Nash if neither side can meaningfully raise $J$ over a short window. We evaluate that pair on the 200-task validation split and then continue the same operator for three rounds with the counterpart frozen. Residual gain is $\max(J-J_0,0)$ at the end of the window. \rev{Table~\ref{tab:probe-strong} in \S\ref{sec:probe} summarizes the results.}

Holding that harness fixed, Phase-P raises $J$ from 0.727 to 0.733, 0.733, and 0.739\rev{, with every per-round change below 0.03}. Holding that policy fixed, Phase-E writes a new harness fingerprint each round and $J$ falls from 0.727 to 0.721, 0.679, and 0.615. The remaining policy residual is \rev{$+0.012$} and the harness residual is $0$.

\end{document}

%% file: math_commands.tex
\usepackage{amsmath,amsfonts,bm}

\def\eqref#1{equation~\ref{#1}}

\def\1{\bm{1}}

\DeclareMathAlphabet{\mathsfit}{\encodingdefault}{\sfdefault}{m}{sl}
\SetMathAlphabet{\mathsfit}{bold}{\encodingdefault}{\sfdefault}{bx}{n}

